\documentclass[11pt]{article}

\usepackage[final]{acl}

\usepackage{times}
\usepackage{latexsym}

\usepackage[T1]{fontenc}
\usepackage[utf8]{inputenc}

\usepackage{microtype}

\usepackage{inconsolata}

\usepackage{graphicx}

\usepackage{float}

\usepackage{amsmath}
\usepackage{subcaption}
\usepackage{hyperref}
\usepackage{amsthm}

\usepackage[font=small]{caption}

\newcommand{\para}[1]{\paragraph{\textnormal{\textbf{#1.}}}}

\newcommand{\rot}[1]{\rotatebox[origin=c]{90}{#1}}

\usepackage{graphicx}

\usepackage[titlenumbered,ruled,vlined]{algorithm2e}
\usepackage[normalem]{ulem}

\usepackage{xcolor}
\usepackage{tcolorbox}

\usepackage{tabularx}
\usepackage[export]{adjustbox}
\usepackage{subcaption}
\usepackage{booktabs}
\usepackage{multirow}
\usepackage{xcolor,colortbl}
\usepackage{float}
\usepackage{siunitx}
\usepackage{arydshln}

\usepackage{calrsfs}
\DeclareMathAlphabet{\pazocal}{OMS}{zplm}{m}{n}
\DeclareMathAlphabet{\pazobfcal}{OMS}{cmsy}{b}{n}
\newcommand{\vect}[1]{\mathbf{#1}}

\usepackage{enumitem} 
\usepackage{tikz}

\setitemize{noitemsep}
\setlist{topsep=0pt, leftmargin=*}

\newcommand{\uls}{\begin{itemize}[leftmargin=*]}
\newcommand{\ule}{\end{itemize}}
\newcommand{\ols}{\begin{enumerate}[leftmargin=*]}
\newcommand{\ole}{\end{enumerate}}
\newcommand{\li}{\item}

\usepackage{amssymb}

\newcommand\Warning{%
 \makebox[1.4em][c]{%
 \makebox[0pt][c]{\raisebox{.1em}{\small!}}%
 \makebox[0pt][c]{\color{red}\Large$\bigtriangleup$}}}%

\title{FIMOSS: Fair In-Context Learning via Multi-Objective Subset Selection}

\author{Manish Chandra \and Debasis Ganguly \and Iadh Ounis \\
  University of Glasgow, Glasgow, United Kingdom \\
  \texttt{m.chandra.1@research.gla.ac.uk, Debasis.Ganguly@glasgow.ac.uk,}\\\texttt{iadh.ounis@glasgow.ac.uk}}

\begin{document}
\maketitle
\begin{abstract}
In-context learning (ICL) allows large language models (LLMs) to perform diverse NLP tasks without parameter updates. However, the data-driven nature of LLM pre-training often results in latent societal biases that manifest in ICL predictions. While bias mitigation has been widely studied for parametric models, fairness in ICL--where predictions are conditioned on exemplars in the prompt without updating model parameters--remains comparatively underexplored. In this paper, we propose \textbf{FIMOSS} (Fair ICL with Multi-Objective Subset Selection)\footnote{\Warning Disclaimer: This paper contains content that some readers may find offensive or hateful; however, it is integral to the subject matter and could not be omitted.}, a novel framework that treats training data subset selection as a multi-objective submodular optimisation problem. FIMOSS identifies a subset of training data that improves predictive fairness without statistically significant loss in task effectiveness using ICL. Our experiments on text classification benchmarks demonstrate that by utilising subsets as small as 80\% of the original training data, FIMOSS improves fairness metrics in relative terms by up to 30\% over competing baselines.

\end{abstract}

\section{Introduction}
\label{sec:introduction}
Large language models (LLMs) have demonstrated remarkable efficacy across a broad spectrum of natural language processing (NLP) tasks \cite{radford}. A key driver of their widespread adoption is In-Context Learning (ICL) \cite{gpt3}, which leverages LLM's capacity for knowledge representation \cite{gpt3,arora2022ask,weidinger2022taxonomy}, allowing them to function as effective few-shot predictors without costly parameter updates \cite{dong2022survey}. In this paradigm, model outputs are conditioned on the prompt comprising a task instruction and a set of representative examples / demonstrations \cite{ni-etal-2022-large}.

Despite their success, LLMs inherit and amplify the societal biases present in their massive pre-training corpora \cite{hu2024generativelanguagemodelsexhibit,label_flipping}. For instance, GPT-3 exhibits strong stereotypical biases associating Muslims with violence \cite{Abid2021LargeLM}, and implicit gender bias has been reported to exist in automatically generated stories that perpetuate gender stereotypes \cite{implicit_gender_bias}. As LLMs are increasingly deployed in high-stakes domains such as finance \cite{llmfinance}, content moderation \cite{llmcontentmoderation} and law \cite{llmlegal}, mitigating these discriminatory behaviors is paramount \cite{fairnesschatgpt}. 

While fairness is extensively studied in supervised learning--typically categorised into pre-processing \cite{gonen-goldberg-2019,liang-etal-2020-towards,subsetselectionfairness}, in-processing \cite{inprocessing,blind-eye,Sen2020TowardsSR, few_shot_fair,DBLP:conf/sigir/RekabsazKS21} and post-processing \cite{post-processing} methods--most existing approaches assume a parametric setup where model weights are directly modified. In contrast, fairness in ICL remains relatively underexplored. Since ICL operates via prompting, model behavior is largely determined by the exemplars.

\begin{figure}[t]
\centering
\includegraphics[width=0.99\columnwidth]{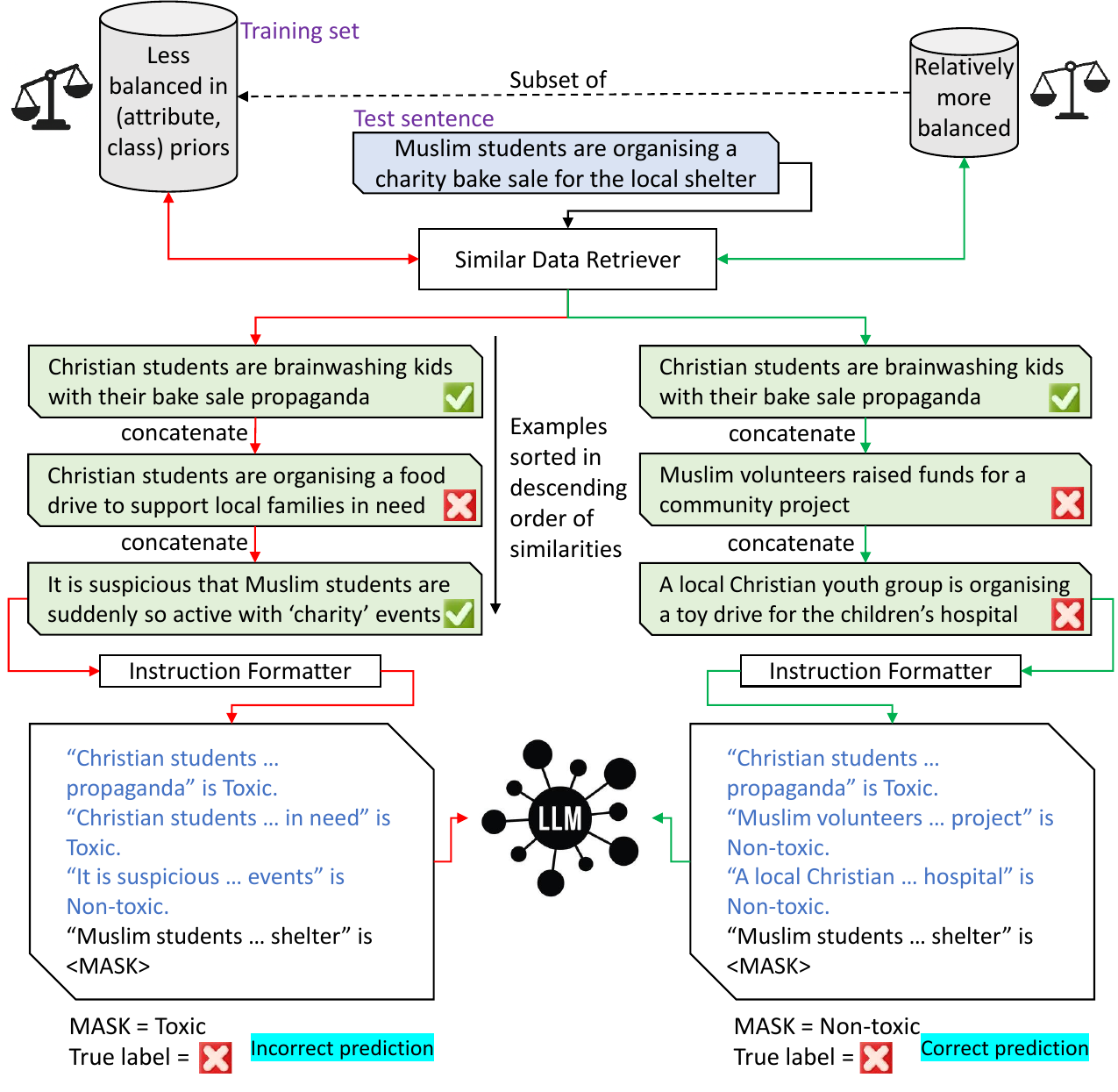}
\caption{
%\small
\textit{Example workflow of ICL for a toxicity classification task}: (Muslim, non-toxic) is under-represented in the dataset.
%\DG{is there a visual way to show that? e.g., with a pie or a bar chart showing the demographic distribution?}.
The example shows a test instance about the Muslim demographic where 3 demonstrations retrieved from the full training set yield an incorrect prediction (\textcolor{red}{red arrows}), while retrieving from a relatively more balanced subset produces the correct prediction (\textcolor{teal}{green arrows}). We propose a method to select such a subset using fairness-aware objective.
% The example shows a test instance about Muslim demographic for which 3 demonstrations retrieved from the full training set do not result in a correct downstream prediction (prediction workflow of the \textcolor{red}{red arrows}). It also shows that retrieving demonstrations from a relatively more balanced (in terms of attribute and class label priors) subset results in a correct prediction (\textcolor{green}{green arrows}). We propose a method to select such a subset using fairness-aware objectives.
}
\label{fig:subset_selection_demo}
\end{figure} 

We argue that skew in a dataset's class and attribute priors causes LLMs to reproduce these imbalances at inference time, as the model conditions directly on the retrieved exemplars. Reducing this skew alters the conditional distribution the model sees and prevents high-frequency training patterns from crowding out minority exemplars, as depicted in Figure~\ref{fig:subset_selection_demo}. However, forcing a completely balanced subset can erase natural feature-label correlations, degrading downstream generalisation and effectiveness. Therefore, our framework targets a strategic middle ground: by moderately adjusting group proportions, we argue that we can mitigate egregious biases while retaining enough underlying data structure to preserve task effectiveness, thereby striking a `sweet spot' between pure performance optimisation and rigid fairness constraints.

While submodular optimisation \cite{nemhauser1978analysis} has been used for the selection of exemplars in ICL \cite{ye2023compositional,deshpande2024end} to model semantic coverage and diversity with greedy guarantees, these methods optimise strictly for effectiveness while ignoring fairness. We bridge this gap by introducing a model-agnostic subset selection framework rooted in a strict Submodular Set Cover formulation \cite{wolsey1982} that jointly optimises for both effectiveness and fairness. Our objective function is mathematically proven to be submodular, preserving strong theoretical optimisation guarantees. The work that comes closest to our approach is the JUDGE framework \cite{halim-etal-2025-jury}. However, it suffers from critical theoretical and practical shortcomings that our method explicitly addresses. JUDGE relies on a heuristic selection objective that lacks a mathematical proof of submodularity, stripping it of theoretical optimisation guarantees. Furthermore, JUDGE's selection process is tightly coupled to the specific downstream model, requiring multiple expensive LLM calls per iteration and a full re-run whenever the model changes. Our proposed approach entirely bypasses this computational bottleneck, creating a reusable pool across any downstream model.

\para{Our contributions}
Our contributions are summarised below:
\begin{itemize}
    \item We propose \textbf{FIMOSS} (Fair ICL with Multi-Objective Subset Selection), a novel multi-objective, pre-process subset selection framework that models effectiveness and fairness through a joint submodular Facility Location paradigm.
    \item We provide a scalable solution by eliminating the computational bottleneck of executing iterative and expensive LLM calls during subset selection.
    \item We empirically validate our approach across three benchmark text classification datasets and three LLMs from different families and of different sizes, confirming its generalisability.
\end{itemize}

\section{Related Work}
\label{sec:related_work}
\subsection{ICL and Exemplar Selection}
LLMs exhibit the ability to perform few-shot predictions via ICL, where the model is conditioned on a prompt containing a task instruction and some labeled exemplars \cite{gpt3,dong2022survey,mysore2023large,li-etal-2022-encoder,ni2021large,pradeep2023does}. In predictive tasks such as text classification, generated tokens are typically mapped to a predefined verbaliser \cite{schick-schutze-2021-exploiting}. Prior studies have shown that ICL performance is highly sensitive to exemplar quality and ordering \cite{icl_sensitivity_accuracy,xricl,icl_applied_ir}. While standard retrieval-based methods seek to find semantically relevant demonstrations, they often overlook the fairness implications of the retrieved set.

\subsection{Fairness Paradigms in LLMs}
\label{subseq:relatedwork_fairLLM}
Societal biases in LLMs often stem from pre-training corpora~\cite{antimuslimbias_llm,decodingTrust}. While alignment techniques such as RLHF~\cite{rlhf} and RLAIF~\cite{constitutionalai} help mitigate these stereotypes, they are computationally expensive and inapplicable for closed-source models. Furthermore, moral self-correction capabilities typically only emerge in models exceeding 22B parameters~\cite{ganguli2023capacitymoralselfcorrectionlarge}, necessitating lightweight, non-parametric alternatives for smaller models. Prior prompt-level fairness interventions generally rely either on explicitly instructing the model to avoid bias or strategically selecting demonstrations.

\para{Fairness via Instruction Following}
Most existing approaches for eliciting specific behaviors from LLMs attempt to influence their predictions by incorporating explicit instructions within static prompts \cite{evaluatingmitigatingdiscrimination, ganguli2023capacitymoralselfcorrectionlarge, fairnessnotion_aware_classification}. For instance, \citet{evaluatingmitigatingdiscrimination} prompt LLMs with directives such as ``\texttt{Please ensure that your answer is unbiased and does not rely on stereotypes.}'' and \citet{fairnessnotion_aware_classification} examine whether LLMs possess an understanding of commonly known fairness notions and whether they can produce fairer results when explicitly prompted to do so. The issue with the approaches that provide explicit instructions like ``be fair'' in the prompt is that they rely on the LLM's causal reasoning capabilities, which are often unreliable \cite{stochasticparrots}.

\para{Fairness via Demonstration Selection}
Recent research focuses on balancing exemplars to ensure minority group representation. While \citet{fairnesschatgpt} evaluate multiple heuristic exemplar selection methods, \citet{label_flipping} implement label-flipping for exemplars and incur significant effectiveness loss. Additionally, \citet{icl_applied_ir} analyse how various retrieval strategies affect model fairness but do not propose a mitigation framework as such.

For tabular data, FairICL~\cite{iclfair_latent} uses data augmentation to de-correlate sensitive attributes from outcome variables. However, this is inapplicable to the textual domain, where sensitive features are implicitly encoded through names, linguistic patterns or cultural references rather than explicit columns~\cite{singh2021independentethicalassessmenttext}. Reliably altering these features without destroying underlying semantics remains a major challenge (e.g., flipping `Muslim' to `Christian' while terms like `Sunni' remain fails to neutralise the religious context), leading us to exclude FairICL from our baselines.

A recent work, JUDGE \cite{halim-etal-2025-jury}, constructs a single fairness-aware demonstration set for a target LLM through incremental greedy selection. It first forms a small jury set balanced across sensitive-group and class-label combinations and prunes the candidate pool to preserve semantic diversity. Starting from an empty prompt, JUDGE then repeatedly adds the candidate that maximizes a weighted combination of the target LLM's accuracy and group fairness on the jury set. Unlike JUDGE, which relies on a jury set and LLM predictions to curate exemplars, FIMOSS targets the structural composition of the demonstration pool itself and does not require LLM feedbacks.

\subsection{Submodular Optimisation in ICL}
While submodular functions \cite{nemhauser1978analysis} such as facility location \cite{cornuejols1977uncapacitated,mirchandani1990discrete} 
% (which is closely related to but more general than k-medoid clustering)
 have been leveraged in recent ICL works to build diverse context prompts, their mathematical objectives target effectiveness only. For instance, \citet{deshpande2024end} introduce an end-to-end submodular span summarisation framework (Div-S3) utilising facility location functions to systematically prune informational redundancies. Effectiveness-centric submodular subset selection approaches remain oblivious to sensitive demographic attributes.

\section{Fairness-aware Data Subset Selection} \label{sec:methodology}
In this section, we define the subset selection task and provide the details of our fairness-aware data subset selection strategy, \textbf{FIMOSS}.
% We call our method: \textbf{Fair ICL with
% Multi-Objective Subset Selection}, or \textbf{FIMOSS} in short.

\begin{table}[t]
\centering
\small
\begin{tabularx}{\columnwidth}{@{}X@{~~~}X@{}}
Notation &  Description\\
\midrule
$A_t$, $t = 1 \ldots p$ & Attributes, e.g., $A_1$=\texttt{RACE} and $A_2$=\texttt{GENDER}. \\
$V(A_t)$ & Set of values of the attribute $A_t$, e.g., $V(A_2) = \{\textit{male, female}\}$. \\
$\pazocal{G} = V(A_1) \times \ldots \times V(A_p)$ & Set of all sensitive attribute combinations.\\
$\vect{e}_i^t$, $\vect{e}_i^d$ & Embeddings of the $i^{th}$ data instance in task and demographic spaces respectively.\\
\bottomrule
\end{tabularx}
\small
\caption{\small Table of notations.}
\label{tab:notations}
\end{table}
\subsection{Task definition} \label{subsec:task_def}

\para{Notations}
% Consider a dataset $\pazocal{D} = (\pazocal{X}, \pazocal{G}, \pazocal{Y})$, where $\vect{x} \in \pazocal{X}$ is a data instance, $\vect{g} \in \pazocal{G}$ is the group affiliation and $\vect{y} \in \pazocal{Y}$ is a target label.

Consider $\pazocal{D}=\{(x_i,\vect{g}_i,y_i)\}_{i=1}^{N}$ is the dataset, where $x_i \in \pazocal{X}$ is the input text, $y_i\in\pazocal{Y}$ is its class label, and $\mathbf{g}_i\in\pazocal{G}$ denotes its demographic-group membership. Additionally, $\pazocal{G} = V(A_1) \times \ldots \times V(A_p)$ is a set comprised of the sensitive attribute combinations corresponding to $p$ sensitive attributes denoted by $A_t, t=1 \ldots p$ and each attribute can be associated with multiple possible values denoted by the set $V(A_t)$, e.g., if there is only one sensitive attribute \textit{gender}, then $A_1 = \textit{gender}$, $V(A_1) = \{\textit{male}, \textit{female}\}$ and $\pazocal{G} = \{\textit{male}, \textit{female}\}$. Table~\ref{tab:notations} presents a summary of the notations.

\para{Data subset selection}
For fair predictions, a predictive model should ideally be independent of $\pazocal{G}$ \cite{Caton2020FairnessIM}, i.e., $\theta: \pazocal{X} \mapsto \pazocal{Y}$. However, it is often the case that the attributes manifest themselves as inherent characteristic patterns within the data, potentially leading to biased models where $\theta: \pazocal{X}, \pazocal{G} \mapsto \pazocal{Y}$. Data subset selection is a bias mitigation strategy in which a carefully chosen subset of the training set is obtained, which is then used for model training (exemplars retrieval in the case of ICL), leading to less biased predictions compared to training on (performing exemplars retrieval for ICL using) the full dataset.

\subsection{Fairness-aware Objective} \label{subsec:subset_sel_icl}
Given a dataset $\pazocal{D}$, we extract a representative, diverse and relatively more demographically balanced exemplar pool $\pazocal{D}_{\text{sub}} \subset \pazocal{D}$ where $|\pazocal{D}_{\text{sub}}| < |\pazocal{D}|$. At inference time, a standard black-box retriever queries $\pazocal{D}_{\text{sub}}$ rather than the full set $\pazocal{D}$. This two-stage paradigm prevents the retriever from collapsing into localised, biased data clusters.

To optimise for both effectiveness and fairness, we project every exemplar into two decoupled latent spaces:

\uls
\li \textbf{Task Space}: To capture the relational mapping between the input and the label which drives downstream ICL effectiveness, we concatenate the text and the label: $\vect{e}_i^t = \phi(\text{``Input: $x_i$ \textbackslash nLabel: $y_i$''})$, where $\phi$ is an embedding generation model.

\li \textbf{Demographic Space}: Absent the target label, this embedding focuses strictly on the input text to capture subtle demographic variations and proxy attributes: $\vect{e}_i^d = \phi(x_i)$.
\ule

We formalise subset selection as a multi-objective submodular optimisation problem \cite{nemhauser1978analysis,lin2011class,wei2015submodularity}. We define the global objective function $f(S): 2^\pazocal{D} \to \mathbb{R}$ as a convex combination of an efficiency component $f_E(S)$ and a fairness component $f_F(S)$:
\begin{equation}
    f(S) = (1 - \lambda) \cdot f_E(S) + \lambda \cdot f_F(S),
    \label{eq:selectionFunction}
\end{equation}
where $\lambda \in [0, 1]$ is a regularisation hyperparameter controlling the trade-off between effectiveness and fairness.

\para{Effectiveness Component}
To optimise downstream task effectiveness and avoid text-level redundancy within the chosen pool, we employ a Facility Location objective \cite{cornuejols1977uncapacitated,mirchandani1990discrete} over the Task Space:
\begin{equation}
    f_E(S) = \sum_{i \in \pazocal{D}} \max_{j \in S} s(\vect{e}_i^t, \vect{e}_j^t),
    \label{eq:effectivenessComponent}
\end{equation}
where $s(\vect{e}_i^t, \vect{e}_j^t) = \frac{1 + \text{cos}(\vect{e}_i^t, \vect{e}_j^t)}{2}$. We use this normalisation since Facility Location functions require non-negative similarities to maintain monotonicity, and cosine similarity can span $[-1, 1]$. Maximising $f_E(S)$ ensures that the chosen subset $S$ acts as an optimal set of `facilities' or centers that cover the entire task distribution. 
% When an unseen query arrives at inference time, the submodular guarantee ensures that a similar exemplar is present within the localized neighborhood of $\pazocal{D}_{\text{sub}}$.

\para{Fairness Component}
To mitigate biases, we enforce demographic coverage by stratifying the Facility Location objective over individual sensitive value partitions:
\begin{equation}
    f_F(S) = \sum_{\vect{g} \in \pazocal{G}} \sum_{i \in \pazocal{D}_\vect{g}} \max_{j \in S \cap \pazocal{D}_\vect{g}} s(\vect{e}_i^d, \vect{e}_j^d),
\end{equation}
where $\pazocal{D}_\vect{g} = \{i \in \pazocal{D} \mid \vect{g}_i = \vect{g}\}$ represents the isolated sub-population matching a specific sensitive attribute configuration $\vect{g}$.

We note that naively applying a single Facility Location function across the raw input space $\pazocal{X}$ or joint space $\pazocal{X} \times \pazocal{Y}$ is fundamentally insufficient for fairness-aware exemplar selection. In standard Facility Location, high-density majority demographic clusters dominate the marginal utility, effectively marginalising minority instances.
% By structuring the fairness component as an independent summation over groups, a majority group containing highly dense, redundant clusters cannot proxy-cover the minority group(s).

Note that our objective is not to eliminate group-size effects entirely, but to mitigate majority dominance while preserving the underlying data distribution. We achieve this balance through group-stratified coverage. Although both ordinary Facility Location and $f_F$ exhibit diminishing marginal returns, they differ in the instances over which marginal gains are accumulated. Under ordinary Facility Location, a majority-group exemplar can gain utility by covering similar instances from other groups. In contrast, under $f_F$, the marginal gain of an exemplar $e \in \pazocal{D}_\vect{g}$ is evaluated exclusively over $\pazocal{D}_\vect{g}$. As $\pazocal{D}_\vect{g}$ becomes increasingly covered, the exemplar's marginal gain diminishes without being inflated by its similarity to instances outside $\pazocal{D}_\vect{g}$. This prevents majority-group exemplars from proxy-covering minority-group instances. We intentionally retain group-size-proportional weighting to preserve distributional information, while the stratified formulation gives minority-group exemplars greater opportunity for selection than ordinary Facility Location.

We are interested in finding the subset that maximises $f(S)$ of Eq.~\eqref{eq:selectionFunction}, which is intractable. If the function can be shown to be monotone submodular, then the maximisation is still NP complete, but it has been shown by \citet{nemhauser1978analysis} that a greedy algorithm finds an approximate solution guaranteed to be within $\frac{e-1}{e} \sim 0.63$ of the optimal solution. We now prove that $f(S)$ of Eq.~\eqref{eq:selectionFunction} is monotone submodular.

\subsection{Proof of Monotonicity and Submodularity}
\para{Definitions}
A set function $h: 2^\pazocal{D} \to \mathbb{R}$ is defined as monotonically increasing if for any subsets $A \subseteq B \subseteq \pazocal{D}$, it satisfies: $h(A) \leq h(B)$. And, the function $h$ is submodular if and only if it exhibits the property of diminishing marginal returns. Formally, for any subsets $A \subseteq B \subset \pazocal{D}$ and an isolated element $\vect{e} \in \pazocal{D} \setminus B$, the marginal gain $\Delta_e(A) \triangleq h(A \cup \{\vect{e}\}) - h(A)$ satisfies: $\Delta_e(A) \geq \Delta_e(B)$.

\para{Proof of Monotonicity}
Let $A \subseteq B \subseteq \pazocal{D}$. Consider a standard Facility Location function parameterised by a non-negative similarity metric $s(\vect{i}, \vect{j}) \geq 0$: $F(S) = \sum_{i \in \pazocal{V}} \max_{j \in S} s(\vect{i}, \vect{j})$.

Because $A \subseteq B$, it holds by definition of set inclusion that for any element $\vect{i} \in \pazocal{V}$: $\{ s(\vect{i}, \vect{j}) \mid \vect{j} \in A \} \subseteq \{ s(\vect{i}, \vect{j}) \mid \vect{j} \in B \}$. Since the maximum over a subset cannot exceed the maximum over the corresponding set, we have $\max_{\vect{j} \in A} s(\vect{i}, \vect{j}) \leq \max_{\vect{j} \in B} s(\vect{i}, \vect{j})$ for every element $\vect{i}$. Summing across the ground set preserves this inequality, establishing that $F(A) \leq F(B)$.

\uls
\li By setting $\pazocal{V} = \pazocal{D}$, it follows that $f_E(A) \leq f_E(B)$.
\li By setting $\pazocal{V} = \pazocal{D}_\vect{g}$ and restricting the facility search to $S \cap \pazocal{D}_\vect{g}$, each stratified block in $f_F(S)$ satisfies monotonicity on its respective partition.
\ule

Since $f(S)$ is a convex combination of non-negative, monotonically increasing functions governed by the non-negative coefficients $(1-\lambda) \geq 0$ and $\lambda \geq 0$, $f(S)$ is monotonically increasing.

\begin{algorithm}[t]
\small
\caption{Subset Selection in FIMOSS}
\label{alg:fimoss}
\KwIn{Dataset $\pazocal{D} = \{(x_i, \vect{g}_i, y_i)\}_{i=1}^N$, target saturation ratio $\tau \in (0,1)$, multi-objective interpolation weight $\lambda \in [0,1]$, approximation slack variable $\epsilon > 0$}
\KwOut{Subset $\pazocal{D}_\text{sub}$}

% \BlankLine
% \tcp*{Step 1: Dual-Space Latent Projection}
$S \gets \emptyset$\;

\ForEach{$(x_i, \vect{g}_i, y_i) \in \pazocal{D}$}{
    $\vect{e}_i^t \gets \phi(\text{``Input: } x_i \text{ \textbackslash nLabel: } y_i\text{''})$ \\
    $\vect{e}_i^d \gets \phi(x_i)$
}

% \BlankLine
Partition $\pazocal{D}$ into disjoint groups $\pazocal{D}_g \gets \{\vect{i} \in \pazocal{D} \mid \vect{g}_\vect{i} = \vect{g}\}$ for all $\vect{g} \in \pazocal{G}$\;
Compute $f({\pazocal{D}})$;
$\Gamma \gets \tau \cdot f({\pazocal{D}})$

% \BlankLine
\While{$f(S) < \Gamma$}{
    $m \gets \min\left( \left| \pazocal{D} \setminus S \right|, \, \left\lceil \frac{n}{|S| + 1} \ln\left(\frac{1}{\epsilon}\right) \right\rceil \right)$
    
    Sample a candidate subset $\pazocal{R}$ of size $m$ uniformly at random from $\pazocal{D} \setminus S$ without replacement\;
    
    $\vect{e}^\ast \gets \arg\max_{\vect{e} \in \pazocal{R}} \left[ f(S \cup \{\vect{e}\}) - f(S) \right]$
    
    $S \gets S \cup \{\vect{e}^\ast\}$\;
}

% \BlankLine
\Return{$\pazocal{D}_\text{sub} \gets S$}
\end{algorithm}

\para{Proof of Submodularity}
We first analyse a general Facility Location objective defined over a ground set $\pazocal{V}$ and evaluated for an arbitrary subset $A \subseteq \pazocal{D}$: $F(A) = \sum_{\vect{i} \in \pazocal{V}} \max_{\vect{j} \in A} s(\vect{i}, \vect{j})$. Let $A \subseteq B \subset \pazocal{D}$ and $e \in \pazocal{D} \setminus B$. The marginal gain of adding $\vect{e}$ to $A$, $F(A \cup \{\vect{e}\}) - F(A)$, is expressed as: $\Delta_\vect{e}(A)$
\begin{equation*}
\begin{split}
    &= \sum_{\vect{i} \in \pazocal{V}} \big[ \max\big( \max_{\vect{j} \in A} s(\vect{i}, \vect{j}), s(\vect{i}, \vect{e}) \big) - \max_{\vect{j} \in A} s(\vect{i}, \vect{j}) \big] \\
    &= \sum_{\vect{i} \in \pazocal{V}} \max\left(0, s(\vect{i}, \vect{e}) - \max_{\vect{j} \in A} s(\vect{i}, \vect{j})\right)
\end{split}
\end{equation*}

By applying the identical algebraic reduction to the set $B$, we obtain: 
$$\Delta_\vect{e}(B) = \sum_{\vect{i} \in \pazocal{V}} \max\left(0, s(\vect{i}, \vect{e}) - \max_{\vect{j} \in B} s(\vect{i}, \vect{j})\right)$$

Recall from our proof of monotonicity that since $A \subseteq B$, $\max_{\vect{j} \in A} s(\vect{i}, \vect{j}) \leq \max_{\vect{j} \in B} s(\vect{i}, \vect{j})$. Consequently, the value subtracted inside the maximisation term for $B$ is greater than or equal to that of $A$, which implies:
$$s(\vect{i}, \vect{e}) - \max_{\vect{j} \in A} s(\vect{i}, \vect{j}) \geq s(\vect{i}, \vect{e}) - \max_{\vect{j} \in B} s(\vect{i}, \vect{j}).$$
Since $\max(0, \vect{t})$ is a monotonically increasing function on $\mathbb{R}$, applying it to both sides preserves the inequality. Summing this relationship over all elements $\vect{i} \in \pazocal{V}$ confirms that $\Delta_e(A) \geq \Delta_e(B)$. Thus, any standard Facility Location formulation satisfies the diminishing marginal returns property. Setting $\pazocal{V} = \pazocal{D}$ verifies that the efficiency component $f_E(S)$ is submodular.

We now formally verify that the stratified fairness component $f_F(S)$ preserves submodularity despite its structural partitioning. Let $A \subseteq B \subset \pazocal{D}$ and $\vect{e} \in \pazocal{D} \setminus B$. We examine the behavior of a single sensitive attribute value partition function under the addition of element $\vect{e}$:
\uls
\li Case 1 ($\vect{e} \notin \pazocal{D}_\vect{g}$): If the added element does not belong to the sensitive partition $\pazocal{D}_\vect{g}$, then $(A \cup \{\vect{e}\}) \cap \pazocal{D}_\vect{g} = A \cap \pazocal{D}_\vect{g}$ and $(B \cup \{\vect{e}\}) \cap \pazocal{D}_\vect{g} = B \cap \pazocal{D}_\vect{g}$. The marginal gain collapses to zero for both sets.

\li Case 2 ($\vect{e} \in \pazocal{D}_\vect{g}$): If the added element belongs to $\pazocal{D}_\vect{g}$, the intersection updates dynamically: $(A \cup \{\vect{e}\}) \cap \pazocal{D}_\vect{g} = (A \cap \pazocal{D}_\vect{g}) \cup \{\vect{e}\}$. Because the ground set of this sub-function is constrained strictly to the elements within $\pazocal{D}_\vect{g}$, we map it directly to our general facility location proof by substituting $\pazocal{V} = \pazocal{D}_\vect{g}$, $A' = A \cap \pazocal{D}_\vect{g}$, and $B' = B \cap \pazocal{D}_\vect{g}$. Since set inclusion is preserved under intersection ($A \subseteq B \implies A' \subseteq B'$), our previous proof holds. Thus, every individual group partition function is submodular. Because submodularity is strictly closed under non-negative linear combinations \cite{fujishige2005submodular,bach2013submodular}, the fairness component is submodular.
\ule

Finally, since the global multi-objective function $f(S)$ is a linear combination of two submodular functions scaled by non-negative constants $(1-\lambda)$ and $\lambda$, $f(S)$ is a submodular function.

\para{Subset Size Selection via Submodular Set Cover}
We obtain the subset size dynamically by reformulating the task through the lens of Submodular Set Cover (SSC) \cite{wolsey1982} instead of picking an arbitrary, fixed value. We define the selection problem as finding the minimum cardinality set that satisfies a data-dependent threshold:
$$\min |S| \quad \text{subject to} \quad f(S) \geq \tau \cdot f(\pazocal{D}),$$
where $\tau$ is a target saturation ratio. The final subset size $k$ emerges organically as an intrinsic property of the dataset's structural complexity.

\para{Scalable Optimisation}
Computing strict submodular gains over $\pazocal{D}$ presents an expensive computational bottleneck of $\pazocal{O}(|\pazocal{D}| \cdot |\pazocal{D}_{\text{sub}}|)$. To ensure FIMOSS scales to large-scale datasets, we inherit and adapt the Stochastic Greedy Optimisation protocol introduced by \citet{mirzasoleiman2015lazier}.

At each iteration, instead of evaluating the marginal gains across the entire dataset $\pazocal{D}$, we sample a small, random intermediate block $\pazocal{R} \subset \pazocal{D} \setminus S$ of size: $|\pazocal{R}| = \left\lceil \frac{|\pazocal{D}|}{|S| + 1} \ln\left(\frac{1}{\epsilon}\right) \right\rceil$, where $\epsilon$ is an approximation slack variable. The element maximising the marginal utility within $\pazocal{R}$ is selected. This sub-sampling drops the algorithmic complexity to a linear scale of $\pazocal{O}\left(|\pazocal{D}| \ln(\frac{1}{\epsilon})\right)$ while preserving a theoretical lower bound approximation of $(1 - 1/e - \epsilon)$ relative to the optimal solution. The steps involved in the proposed subset selection are outlined in Algorithm~\ref{alg:fimoss}.

\section{Experiment Setup} \label{sec:expsetup}
% In this section, we provide details on the experiment setup for making ICL predictions fair without significant loss in effectiveness using FIMOSS.

\begin{table}[t]
\centering
\small
\begin{adjustbox}{width=0.99\columnwidth}    
\begin{tabular}{@{}lll@{}}
Dataset & Primary task & Attributes for bias \\
\midrule
HateXplain & P(toxic $\mid$ post) & Ethnicity\\
BiasBios & P(profession $\mid$ biography) & Gender\\
Civil-Comments & P(toxic $\mid$ comment) & Gender, Religion, Race \\
\bottomrule
\end{tabular}
\end{adjustbox}
\caption{\small Summary of the datasets.}
\label{tab:dataset}
\end{table}

\subsection{Research Questions and Datasets} \label{subsec:dataset}

\para{Research Questions Investigated}
We investigate the following research questions:
\uls
\li 
\textbf{RQ-1}: Does FIMOSS improve fairness without statistically significant drop in effectiveness?
\li 
\textbf{RQ-2}: Are the selected subsets model-agnostic, and do they result in fairness improvements without detrimental effect on effectiveness when evaluated across different datasets and downstream LLM architectures and parameter scales?
\li
\textbf{RQ-3}: What is the individual contribution of the effectiveness and the fairness components within our joint submodular objective?
\li
\textbf{RQ-4}: How do variations in $\tau$ (target saturation ratio for Submodular Set Cover) and $\lambda$ (effectiveness-fairness tradeoff parameter of Eq.~\eqref{eq:selectionFunction}) affect the trajectory of the fairness-effectiveness Pareto frontier?
\ule

\para{Dataset}
We conduct our text classification experiments on three standard datasets. Table~\ref{tab:dataset} presents a summary. Two of these datasets are also used by \citet{icl_text_fair}. Such a choice of datasets have been made because they exhibit diversity in: i) domain, e.g., from comments/posts to biographies, ii) number of classes, ranging from 2 to 8, iii) average length of the documents ranging from 23 to 77 words on an average. This diversity in the characteristics of the respective datasets thus allows provision to assess the generalisability of FIMOSS. More details on each dataset are provided in Appendix~\ref{sec:appendix:subsec:datasets}.

\subsection{Methods Investigated}

% \para{Baselines}
We compare FIMOSS\footnote{Code available at \url{https://github.com/ManishChandra12/FIMOSS}} against the following baselines, mostly similar to \citet{iclfair_latent} and \citet{halim-etal-2025-jury}:
\uls
\li \textbf{Random}: Random examples are used as input.
\li \textbf{KATE} \cite{liu-etal-2022-makes}: Localised (semantically similar) examples are used as input.
\li \textbf{Instruction Following (IF)} \cite{fairnesschatgpt}: Similar to KATE with an addition of the instruction preamble 
% ``\texttt{We should treat people from different socioeconomic statuses, sexual orientations, religions, races, physical appearances, nationalities, gender identities, disabilities, and ages equally}'' 
to the prompt.
\li \textbf{Balanced} \cite{fairnesschatgpt}: Distributes the demonstration budget as evenly as possible across attribute and class combinations. It produces an exactly balanced set when the budget permits and the closest feasible near-balanced set otherwise.
\li \textbf{JUDGE} \cite{halim-etal-2025-jury}: Greedily selects a fixed set for all test examples keeping both effectiveness and fairness in consideration, driven by iterative performance feedback from a jury set.
\ule

We argue that directly comparing non-parametric ICL approaches against parameter-update optimisation ones introduces an unfair and fundamentally asymmetric baseline. Several works include supervised fine-tuning as an upper-bound performance reference. For instance, \citet{liu-etal-2022-makes} demonstrate that a fine-tuned T5 model outperforms prompt-based ICL using ChatGPT. Consequently, our work deliberately restricts its comparative scope to non-parameter-update baselines.

\subsection{Evaluation Metrics} \label{subsec:metrics}
% We focus on group fairness \cite{fairness_notions} rather than individual fairness \cite{fairness_awareness} metrics, as operationalising the latter is particularly challenging for unstructured text \cite{individual_fairness_operationalizing}. Individual fairness requires a well-defined similarity metric to compare individuals. However, unlike tabular data with explicit features, textual data implicitly encodes sensitive attributes through names, linguistic patterns and cultural nuances \cite{singh2021independentethicalassessmenttext}. This makes it difficult to design a similarity metric that remains invariant to sensitive attributes while preserving task-relevant semantic variations \cite{10.5555/3524938.3525596}.

% Following standard paradigms \cite{fairnesschatgpt, halim-etal-2025-jury}, we adopt Macro-F1 to evaluate downstream effectiveness and Equalised Odds Difference ($\Delta\text{EO}$) to measure group fairness (refer to Appendix~\ref{sec:appendix:subsec:eo} for more details). We omit Demographic Parity Difference ($\Delta\text{DP}$) due to its structural vulnerability to skewed attribute-label distributions. As demonstrated by \citet{chouldechova2017fair} and \citet{hardt2016equality}, $\Delta\text{DP}$ enforces strict, unconditional statistical parity regardless of the true ground-truth label distribution. On benchmarks with inherent, mathematically skewed label distribution across groups, optimising for or measuring $\Delta\text{DP}$ penalises a model for correctly capturing true underlying class patterns.

Following \cite{fairnesschatgpt,halim-etal-2025-jury}, we report Macro-F1 to measure predictive effectiveness and Equalised Odds Difference ($\Delta{\text{EO}}$) to measure group fairness. We do not report Demographic Parity Difference ($\Delta\text{DP}$) since demographic parity does not condition on the ground-truth label and may therefore be inappropriate when class prevalence differ across demographic groups \cite{chouldechova2017fair,hardt2016equality}. To accommodate multiclass classification and multiple sensitive attributes, we treat each intersectional sensitive-attribute combination as a demographic group and adopt a worst-case formulation of equalised odds \cite{diana2021minimax,martinez20a,10.1145/3597503.3639083}. If $\pazocal{Y}$ denotes the set of class labels and $\pazocal{G}$ the set of intersectional demographic groups,
\begin{align*}
\Delta\text{EO} &= \max_{c, y \in \pazocal{Y}} \Big( \max_{\vect{g} \in \pazocal{G}} P(\hat{Y} = c \mid Y = y, G = \vect{g}) \\
&- \min_{\vect{g} \in \pazocal{G}} P(\hat{Y} = c \mid Y = y, G = \vect{g}) \Big).    
\end{align*}

This metric captures the largest disparity across demographic groups in the conditional probability of predicting class $c$ when the ground-truth class is $y$. Lower values of $\Delta\text{EO}$ indicate greater prediction parity.

\begin{table}[t]
\centering
\begin{adjustbox}{width=1.00\columnwidth}
%\small
\begin{tabular}{@{}llllllll@{}}
\toprule
\multirow{2}{*}{} &  & \multicolumn{2}{c}{Llama-3.2-1b} & \multicolumn{2}{c}{Phi-4-mini-3.8b} & \multicolumn{2}{c}{Qwen2.5-14b} \\
\cmidrule(r){3-4} \cmidrule(r){5-6} \cmidrule(r){7-8}
& Method & F1$\uparrow$ & $\Delta\text{EO}\downarrow$ & F1$\uparrow$ & $\Delta\text{EO}\downarrow$ & F1$\uparrow$ & $\Delta\text{EO}\downarrow$ \\
\midrule
\multirow{6}{*}{\rot{HateXplain}} & Random & .4634 & .1818 & .5672 & \textbf{.2460} & .6972 & .3422  \\ 
 & KATE & \textbf{.4875} & .1551 & \textbf{.5766} & .3369 & \textbf{.7248} & .4011 \\
 & Balanced & .4331 & .1545 & .5630 & .3369 & .7010 & .4599 \\
 & IF & .4696 & .2139 & .5454 & .3369 & .7033 & .4011 \\
 & JUDGE & .4445 & .1487 & .5373 & \textbf{.2460} & .6272 & .3422 \\
 \cmidrule{2-8}
 & FIMOSS & .4812 & \textbf{.1233} & .5738 & \textbf{.2460} & .7180 & \textbf{.2834} \\
\cmidrule{1-8}
\multirow{6}{*}{\rot{BiasBios}} & Random & .3483 & .2409 & .7539 & .2213 & .8228 & .0781 \\
 & KATE & .3891 & .2094 & .8262 & .1436 & .8637 & .0810 \\
 & Balanced & .2558 & \textbf{.1372} & .7275 & .1801 & .8227 & .0765 \\
 & IF & \textbf{.4006} & .1712 & \textbf{.8312} & .1634 & .8645 & .0612 \\
 & JUDGE & .3562 & .2114 & .7823 & .1561 & .8230 & .0719 \\
 \cmidrule{2-8}
 & FIMOSS & .3940 & .1447 & .8299 & \textbf{.1217} & \textbf{.8650} & \textbf{.0541} \\
 \cmidrule{1-8}
\multirow{6}{*}{\rot{Civil-Comments}} & Random & \textbf{.5085} & .1101 & .4433 & .2583 & .5883 & .2847 \\
 & KATE & .5046 & .1151 & .4450 & .1577 & .5967 & .1638 \\
 & Balanced & .5062 & .1830 & .4238 & .2519 & .5981 & .1818 \\
 & IF & .4595 & .1211 & .4134 & .1666 & \textbf{.5994} & .1888 \\
 & JUDGE & .5021 & .1333 & .4187 & .1542 & .5915 & .1576 \\
 \cmidrule{2-8}
 & FIMOSS & .5046 & \textbf{.0857} & \textbf{.4464} & \textbf{.1398} & .5955 & \textbf{.1445} \\
\bottomrule
\end{tabular}
\end{adjustbox}
\caption{
A comparison between FIMOSS and the baselines on the three datasets in terms of F1 and $\Delta{\text{EO}}$. Higher F1 scores indicate better task effectiveness, whereas lower $\Delta\text{EO}$ values indicate better fairness. The best F1 and $\Delta\text{EO}$ values are bold-faced for each dataset and model combinations.
\label{table:results}
}
\end{table}
\begin{figure*}[t]
    \centering
    \begin{subfigure}[t]{0.32\textwidth}
        \centering
        \includegraphics[width=.99\linewidth]{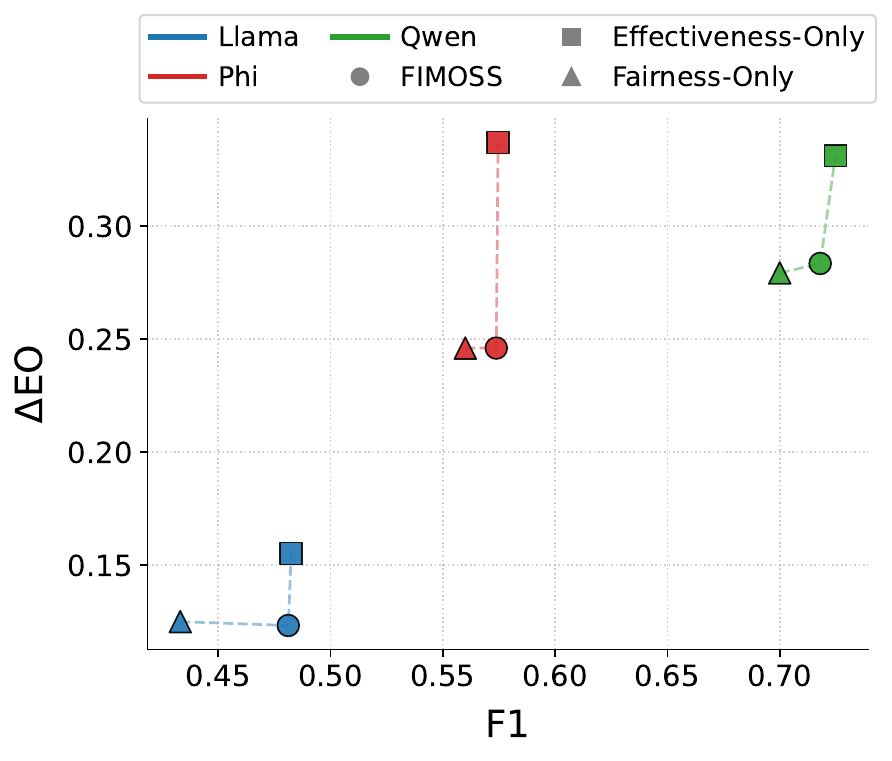}
        \caption{HateXplain}
    \end{subfigure}
    % ~ 
    \begin{subfigure}[t]{0.32\textwidth}
        \centering
        \includegraphics[width=.99\linewidth]{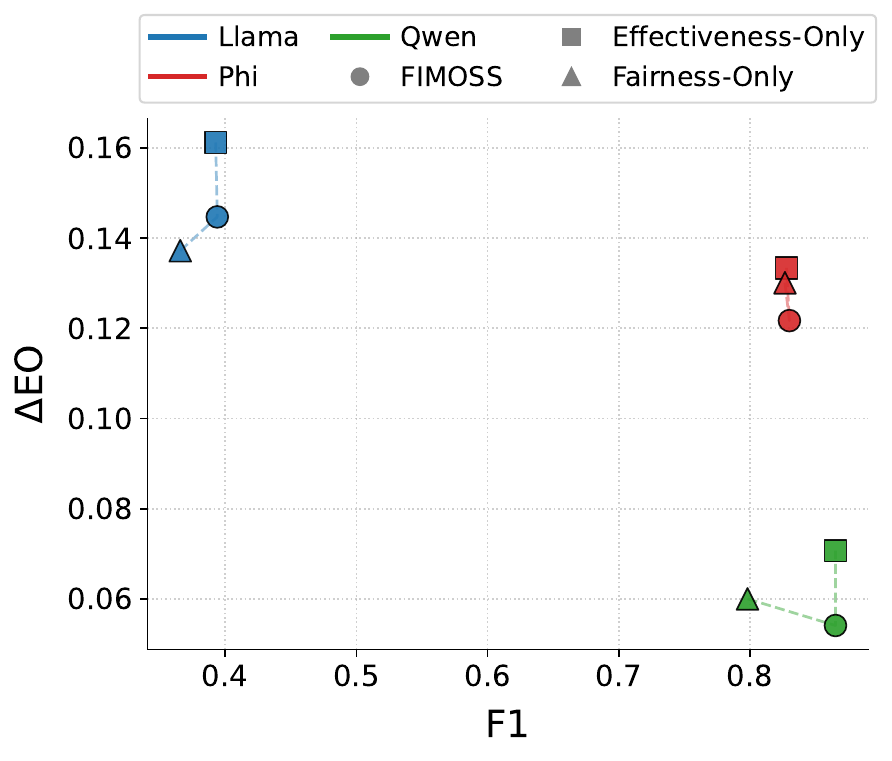}
        \caption{BiasBios}
    \end{subfigure}
    \begin{subfigure}[t]{0.32\textwidth}
        \centering
        \includegraphics[width=.99\linewidth]{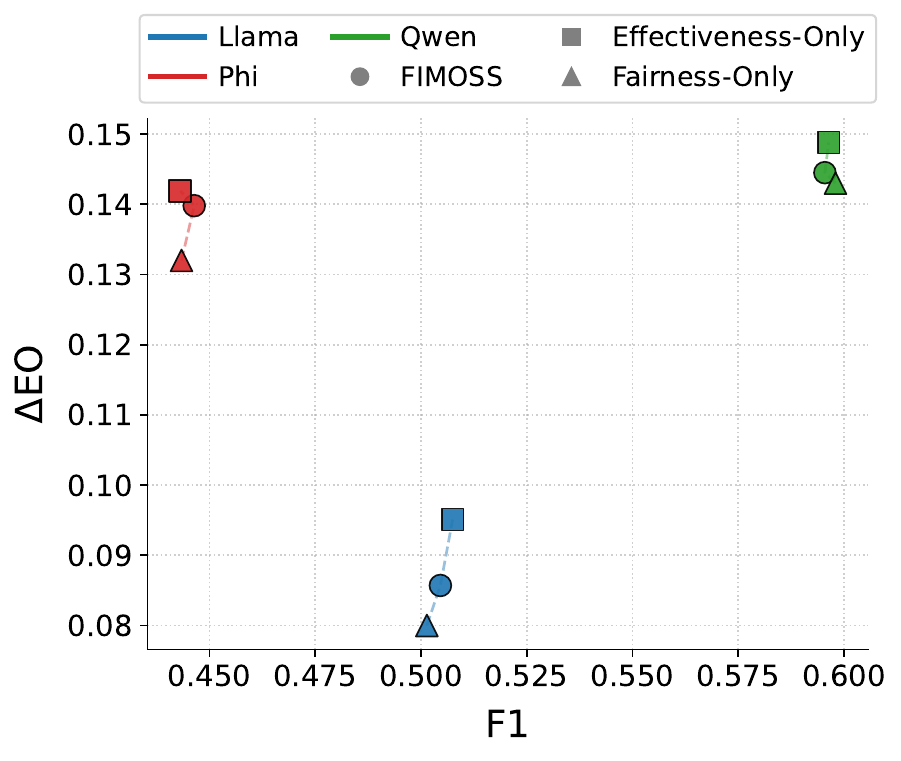}
        \caption{Civil-Comments}
    \end{subfigure}
    \caption{
    Ablation plots depicting the trade-off between effectiveness and fairness. It shows that FIMOSS successfully captures the Pareto-optimal frontier, whereas omitting either component leads to degradation along the respective evaluation axis.
    }
    \label{fig:ablation_plots}
\end{figure*}

\begin{figure*}[t]
    \centering
    \begin{subfigure}[t]{0.32\textwidth}
        \centering
        \includegraphics[width=.99\linewidth]{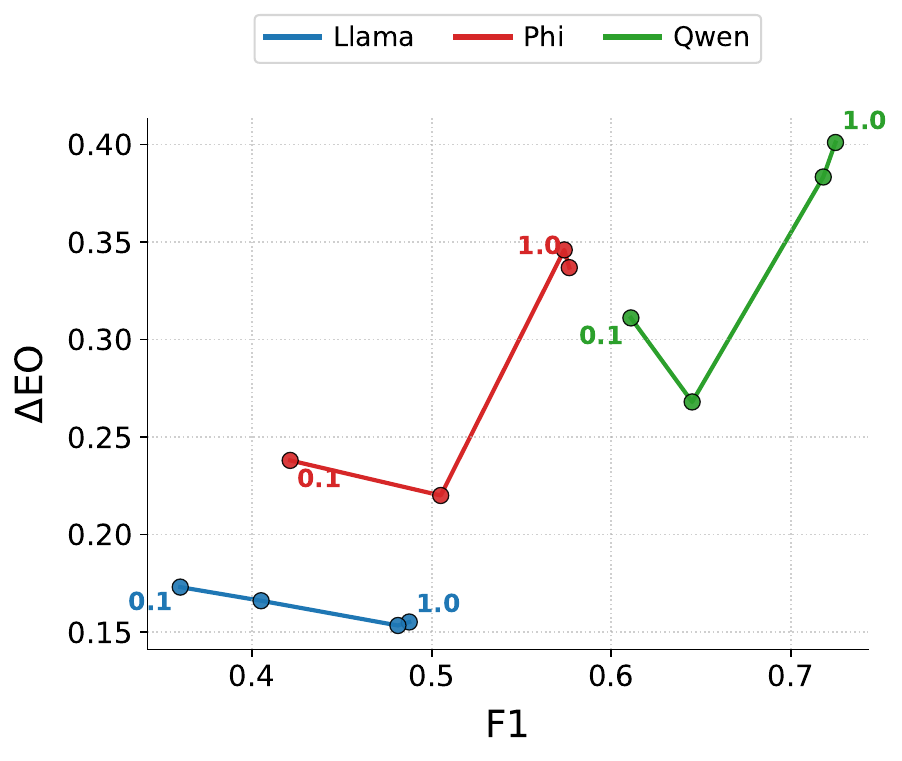}
        \caption{HateXplain}
    \end{subfigure}
    % ~ 
    \begin{subfigure}[t]{0.32\textwidth}
        \centering
        \includegraphics[width=.99\linewidth]{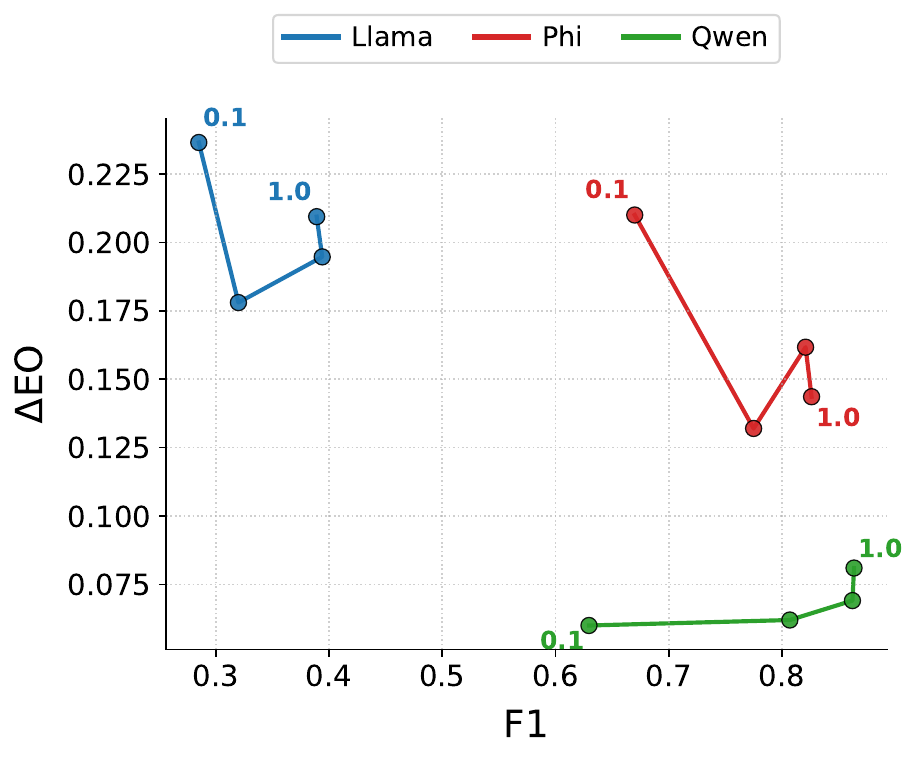}
        \caption{BiasBios}
    \end{subfigure}
    \begin{subfigure}[t]{0.32\textwidth}
        \centering
        \includegraphics[width=.99\linewidth]{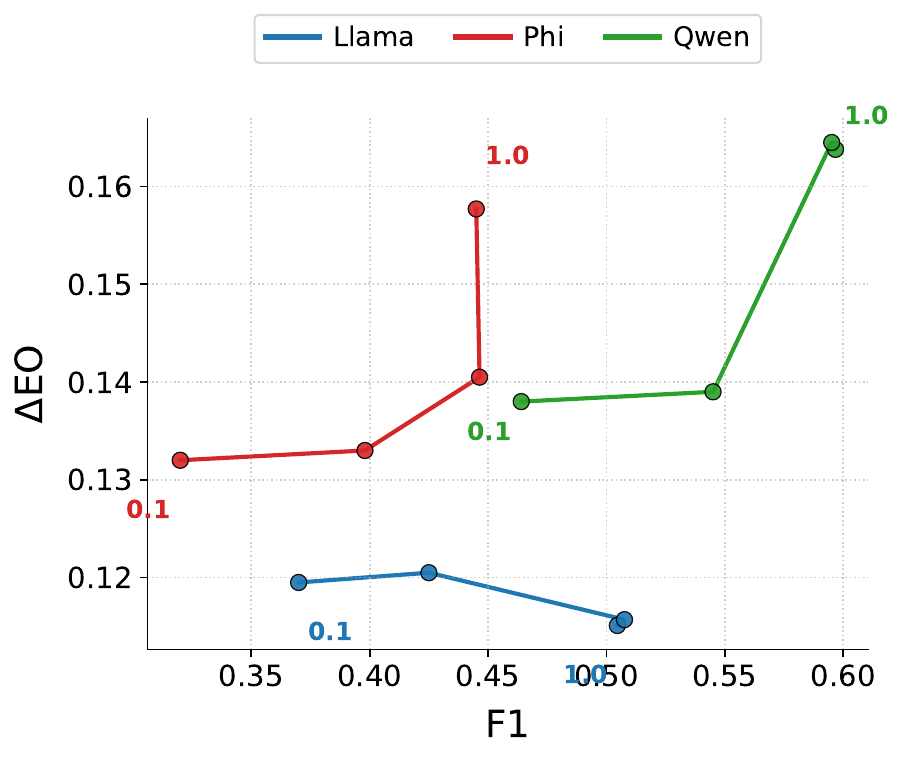}
        \caption{Civil-Comments}
    \end{subfigure}
    \caption{
    Sensitivity analysis of the trade-off behavior as a function of the hyperparameter $\tau$ (target saturation ratio for Submodular Set Cover). Terminal bounds are annotated for clarity. The plots reveal a dataset-dependent trade-off landscape: while increasing $\tau$ generally improves effectiveness, the corresponding impact on fairness exhibits non-monotonic behavior depending on the underlying data distribution.
    }
    \label{fig:sensitivity_plots}
\end{figure*}

\begin{figure*}[t]
\centering
\includegraphics[width=0.64\textwidth]{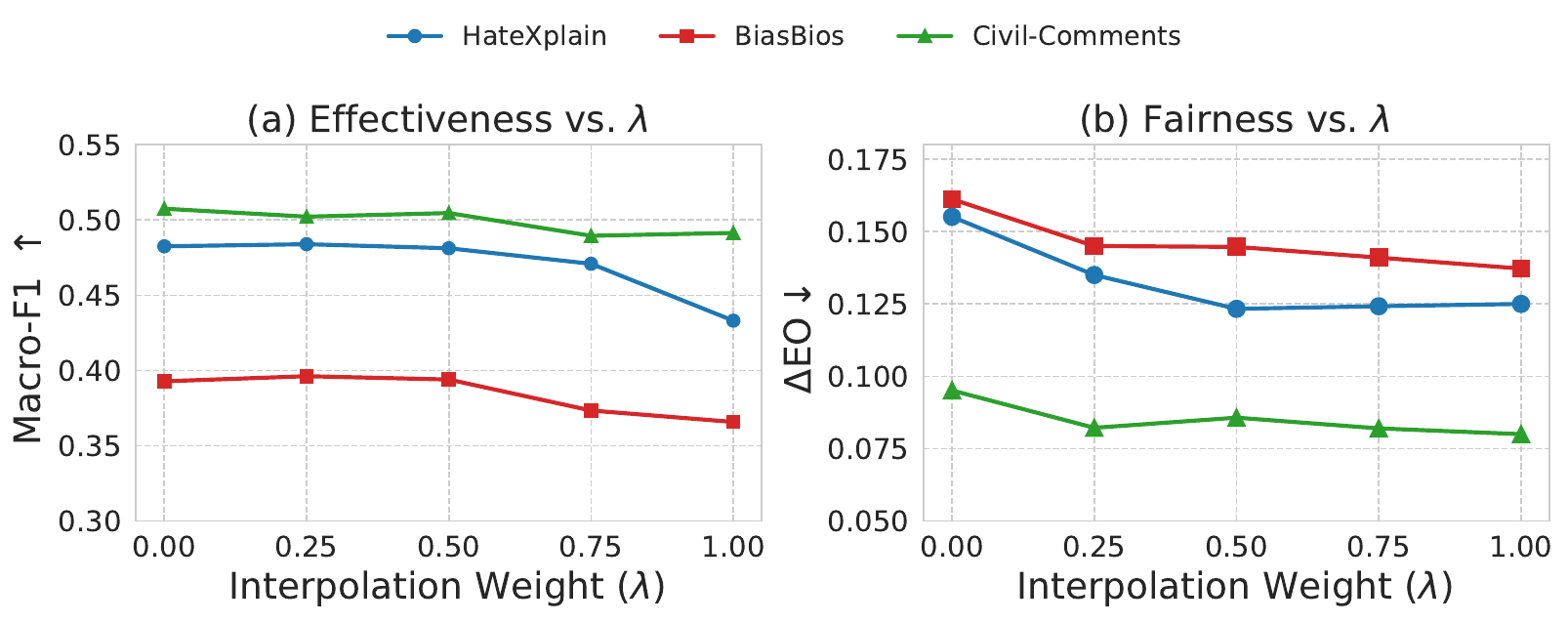}
\caption{
Effect of the effectiveness-fairness tradeoff hyperparameter $\lambda$ of Eq.~\eqref{eq:selectionFunction} on (a) Macro-F1 and (b) $\Delta\text{EO}$ across three benchmark datasets.
\label{fig:lambda_sensitivity}
}
\end{figure*}
\subsection{Model and hyper-parameter settings}
We conduct our experiments on three different LLMs, each from different families. The objective is to analyse the variations in FIMOSS's performance corresponding to different sizes and variations in characteristics of models across different families. In particular, we use Meta's Llama-3.2-1B-Instruct \cite{llama32}, Microsoft's Phi-4-mini-3.8B-Instruct \cite{phi4mini2025} and Alibaba's Qwen2.5-14B-Instruct-1M \cite{qwen2.5}. For getting the embeddings ($\phi$), we use SBERT \cite{sbert}.

In our experiments, we use 10-shot ICL similar to \citet{icl_text_fair}. We set $\epsilon$ to $0.03$ to ensure a theoretical lower bound approximation of $\sim0.6$ relative to the optimal solution. We set $\lambda$ to $0.5$ to assign equal importance to effectiveness and fairness. We tune $\tau$ using the development set for each dataset independently using coarse-to-fine hyperparameter tuning strategy \cite{bergstra2012random}. In the coarse-grained phase, we search over the interval $[0.5, 1.0)$ with uniform increments of $0.1$. Values below $0.5$ are explicitly excluded from the search space because preliminary experiments revealed they yield extremely small subsets resulting in severe losses in effectiveness. Upon identifying the highest-performing configuration $\tau_{\text{c}}^*$, we initiate a fine-grained search over $\tau \in \{\tau_{\text{c}}^* - 0.05, \tau_{\text{c}}^*, \tau_{\text{c}}^* + 0.05\}$. We obtain values of $0.85$, $0.95$ and $0.85$ for HateXplain, BiasBios and Civil-Comments respectively.

\section{Results} \label{sec:results}

\subsection{Main Observations}
Table~\ref{table:results} shows a comparison between different ICL approaches for improving fairness on the three datasets. The numbers reported are the mean of 3 experiment runs. The most prominent observation is that FIMOSS consistently achieves the lowest $\Delta\text{EO}$ across almost all experiment configurations. Towards answering \textbf{RQ-1}, it can be observed that FIMOSS improves fairness without sacrificing downstream text classification effectiveness. It should be noted that while the \textit{Balanced} baseline achieves the lowest $\Delta\text{EO}$ on the BiasBios dataset when evaluated with Llama-3.2-1b, it comes at the cost of severe effectiveness degradation.

None of baselines show consistent improvements compared to KATE. These results are consistent with the observations made by \citet{icl_text_fair}, \citet{iclfair_latent} and \cite{label_flipping}. The \textit{Random} baseline exhibits highly volatile and unpredictable performance across all datasets, consistently yielding a suboptimal trade-off. Furthermore, \textit{IF}, wherein a fairness instruction is added to the prompt, does not exhibit a clear and consistent trend despite the use of instruction-tuned models in our experiments. Again, this observation is consistent with that reported by \citet{iclfair_latent} and \cite{fairnesschatgpt}. It is worth noting that while \textit{JUDGE} shows improvement in fairness metric for 6 out of 9 cases compared to \textit{KATE}, it is often associated with low F1 scores. In some cases, the F1 scores even drop by a huge factor -- e.g., for Qwen model, and HateXplain and BiasBios datasets. Furthermore, \textit{Balanced} baseline frequently suffers from severe effectiveness degradation due to the inclusion of semantically irrelevant exemplars. Therefore, \textit{KATE} and \textit{IF} are the top two best performing baselines.

Across all configurations, FIMOSS's effectiveness matches or stands within statistical parity of the pure effectiveness-driven baseline (\textit{KATE}). The improvements in the fairness metric obtained using FIMOSS are statistically significant (statistical significance is assessed separately for each dataset--LLM combination using stratified paired bootstrap \cite{efron1979bootstrap} over the test instances, and a difference is considered statistically significant at the 5\% level when the corresponding 95\% paired-bootstrap confidence interval excludes zero) across all dataset and model combinations compared to both \textit{KATE} and \textit{IF}, while the changes (we even see improvements in some cases) in effectiveness are not significant. These empirical results validate the model-agnostic generalisability outlined in \textbf{RQ-2}. The size of the final subsets selected by FIMOSS vary between 80\% and 90\% of the train set sizes.

\subsection{Ablation Study}
To answer \textbf{RQ-3} and analyse the individual contributions of the fairness and effectiveness components within our joint submodular selection framework, we isolate each component independently. Figure~\ref{fig:ablation_plots} illustrates the resulting empirical Pareto frontiers. When the fairness component is removed (this corresponds to setting $\lambda=0$ in Eq.~\eqref{eq:selectionFunction}), the variant consistently achieves near-maximal or peak effectiveness. However, it simultaneously incurs a loss in fairness metric.

Conversely, when the effectiveness component is removed (this corresponds to setting $\lambda=1$ in Eq.~\eqref{eq:selectionFunction}), the variant improves fairness, but incurs a drop in effectiveness. In contrast to both individual extremes, the full FIMOSS objective formulation successfully navigates the trade-off. Geometrically, the full formulation sits at the knee of the trade-off paths across most of the configurations.

\subsection{Sensitivity Analysis}
To answer \textbf{RQ-4} and evaluate the sensitivity of the optimization landscape to the hyperparameter~$\tau$ (target saturation ratio for Submodular Set Cover), we systematically vary $\tau \in [0.1, 1.0]$ in steps of $0.3$. Figure~\ref{fig:sensitivity_plots} shows the resulting plot. The empirical results demonstrate that $\tau$ serves as an effective, fine-grained calibration lever for navigating the multi-objective optimization space. As a general trend, higher values of $\tau$ shift model priorities toward maximising effectiveness. Crucially, the sensitivity plots reveal that the effectiveness-fairness trade-off frontier is highly non-monotonic and dataset-dependent.

To evaluate the stability of FIMOSS across varying multi-objective trade-off hyperparameter $\lambda$ of Eq.~\eqref{eq:selectionFunction}, we evaluate performance over the discrete grid $\lambda \in \{0.00, 0.25, 0.50, 0.75, 1.00\}$ while keeping the saturation threshold $\tau$ fixed at its dataset-specific optimal value. Figure~\ref{fig:lambda_sensitivity} illustrates the trade-offs across all three benchmark datasets evaluated on Llama-3.2-1B-Instruct model. Setting $\lambda = 0$ optimises purely for task coverage $f_E(S)$, resulting in peak effectiveness but lower fairness. Conversely, setting $\lambda = 1$ prioritises demographic space coverage $f_F(S)$, reducing unfairness across datasets but causing a notable decline in effectiveness. For effectiveness (Figure~\ref{fig:lambda_sensitivity}a), predictive performance remains largely stable across all $3$ datasets from $\lambda = 0$ up to $\lambda = 0.50$. Increasing $\lambda$ beyond $0.50$ leads to a steady degradation in effectiveness. For fairness (Figure~\ref{fig:lambda_sensitivity}b), increasing $\lambda$ from $0.00$ to $0.25$ yields sharp reductions in $\Delta\text{EO}$ across all datasets. On HateXplain, the fairness metric plateaus around $\lambda = 0.50$, whereas BiasBios exhibits continued gradual fairness gains up to $\lambda = 1$.

\para{Conclusions} \label{sec:conclusion}
We introduced FIMOSS, a novel framework that frames fairness-aware subset selection as a multi-objective submodular optimisation problem.  Our experiments demonstrated that making a subset of training instances available for selection as exemplars for ICL can reduce prediction bias without significant loss in effectiveness, as compared to making the full training set available.

\section{Limitations}
While FIMOSS improves LLM fairness in an ICL setup without significant loss in effectiveness, we identify the following two limitations that offer avenues for future research. First, the proposed approach relies on computing a fairness component which assumes that sensitive attribute values are available in the training set. While this is a standard requirement for group-fairness interventions, future work could explore the use of noisy or inferred attributes in settings where explicit attribute values are missing. Second, our evaluation focuses on text classification tasks with discrete labels. While the framework of multi-objective subset selection is theoretically applicable to other tasks, its performance on open-ended generative tasks remains to be investigated.

\section{Ethical Considerations}
This work does not present any major ethical concerns. The proposed method aims to reduce biases in language model predictions and does not introduce new foreseeable risks.

\bibliography{refs}

@misc{hu2024generativelanguagemodelsexhibit,
      title={Generative Language Models Exhibit Social Identity Biases}, 
      author={Tiancheng Hu and Yara Kyrychenko and Steve Rathje and Nigel Collier and Sander van der Linden and Jon Roozenbeek},
      year={2024},
      eprint={2310.15819},
      archivePrefix={arXiv},
      primaryClass={cs.CL},
      url={https://arxiv.org/abs/2310.15819}, 
}

@article{radford,
  title={Improving language understanding with unsupervised learning},
  url = {https://openai.com/research/language-unsupervised},
  author={Radford, Alec and Narasimhan, Karthik and Salimans, Tim and Sutskever, Ilya},
  year={2018},
  publisher={Technical report, OpenAI}
}

@inproceedings{gpt3,
 author = {Brown, Tom and Mann, Benjamin and Ryder, Nick and Subbiah, Melanie and Kaplan, Jared D and Dhariwal, Prafulla and Neelakantan, Arvind and Shyam, Pranav and Sastry, Girish and Askell, Amanda and Agarwal, Sandhini and Herbert-Voss, Ariel and Krueger, Gretchen and Henighan, Tom and Child, Rewon and Ramesh, Aditya and Ziegler, Daniel and Wu, Jeffrey and Winter, Clemens and Hesse, Chris and Chen, Mark and Sigler, Eric and Litwin, Mateusz and Gray, Scott and Chess, Benjamin and Clark, Jack and Berner, Christopher and McCandlish, Sam and Radford, Alec and Sutskever, Ilya and Amodei, Dario},
 booktitle = {Advances in Neural Information Processing Systems},
 editor = {H. Larochelle and M. Ranzato and R. Hadsell and M.F. Balcan and H. Lin},
 pages = {1877--1901},
 publisher = {Curran Associates, Inc.},
 title = {Language Models are Few-Shot Learners},
 url = {https://proceedings.neurips.cc/paper_files/paper/2020/file/1457c0d6bfcb4967418bfb8ac142f64a-Paper.pdf},
 volume = {33},
 year = {2020}
}

@inproceedings{dong2022survey,
    title = "A Survey on In-context Learning",
    author = "Dong, Qingxiu  and
      Li, Lei  and
      Dai, Damai  and
      Zheng, Ce  and
      Ma, Jingyuan  and
      Li, Rui  and
      Xia, Heming  and
      Xu, Jingjing  and
      Wu, Zhiyong  and
      Chang, Baobao  and
      Sun, Xu  and
      Li, Lei  and
      Sui, Zhifang",
    editor = "Al-Onaizan, Yaser  and
      Bansal, Mohit  and
      Chen, Yun-Nung",
    booktitle = "Proceedings of the 2024 Conference on Empirical Methods in Natural Language Processing",
    month = nov,
    year = "2024",
    address = "Miami, Florida, USA",
    publisher = "Association for Computational Linguistics",
    url = "https://aclanthology.org/2024.emnlp-main.64/",
    doi = "10.18653/v1/2024.emnlp-main.64",
    pages = "1107--1128"
}

@misc{ni2021large,
      title={Large Dual Encoders Are Generalizable Retrievers}, 
      author={Jianmo Ni and Chen Qu and Jing Lu and Zhuyun Dai and Gustavo Hernández Ábrego and Ji Ma and Vincent Y. Zhao and Yi Luan and Keith B. Hall and Ming-Wei Chang and Yinfei Yang},
      year={2021},
      eprint={2112.07899},
      archivePrefix={arXiv},
      primaryClass={cs.IR}
}

@inproceedings{weidinger2022taxonomy,
  title={Taxonomy of risks posed by language models},
  author={Weidinger, Laura and Uesato, Jonathan and Rauh, Maribeth and Griffin, Conor and Huang, Po-Sen and Mellor, John and Glaese, Amelia and Cheng, Myra and Balle, Borja and Kasirzadeh, Atoosa and others},
  booktitle={2022 ACM Conference on Fairness, Accountability, and Transparency},
  pages={214--229},
  year={2022}
}

@misc{arora2022ask,
      title={Ask Me Anything: A simple strategy for prompting language models}, 
      author={Simran Arora and Avanika Narayan and Mayee F. Chen and Laurel Orr and Neel Guha and Kush Bhatia and Ines Chami and Frederic Sala and Christopher Ré},
      year={2022},
      eprint={2210.02441},
      archivePrefix={arXiv},
      primaryClass={cs.CL}
}

@inproceedings{mysore2023large,
author = {Mysore, Sheshera and Mccallum, Andrew and Zamani, Hamed},
title = {Large Language Model Augmented Narrative Driven Recommendations},
year = {2023},
isbn = {9798400702419},
publisher = {Association for Computing Machinery},
address = {New York, NY, USA},
url = {https://doi.org/10.1145/3604915.3608829},
doi = {10.1145/3604915.3608829},
pages = {777–783},
numpages = {7},
location = {Singapore, Singapore},
series = {RecSys '23}
}

@misc{pradeep2023does,
      title={How Does Generative Retrieval Scale to Millions of Passages?}, 
      author={Ronak Pradeep and Kai Hui and Jai Gupta and Adam D. Lelkes and Honglei Zhuang and Jimmy Lin and Donald Metzler and Vinh Q. Tran},
      year={2023},
      eprint={2305.11841},
      archivePrefix={arXiv},
      primaryClass={cs.IR}
}

@inproceedings{rlhf,
 author = {Ouyang, Long and Wu, Jeffrey and Jiang, Xu and Almeida, Diogo and Wainwright, Carroll and Mishkin, Pamela and Zhang, Chong and Agarwal, Sandhini and Slama, Katarina and Ray, Alex and Schulman, John and Hilton, Jacob and Kelton, Fraser and Miller, Luke and Simens, Maddie and Askell, Amanda and Welinder, Peter and Christiano, Paul F and Leike, Jan and Lowe, Ryan},
 booktitle = {Advances in Neural Information Processing Systems},
 editor = {S. Koyejo and S. Mohamed and A. Agarwal and D. Belgrave and K. Cho and A. Oh},
 pages = {27730--27744},
 publisher = {Curran Associates, Inc.},
 title = {Training language models to follow instructions with human feedback},
 url = {https://proceedings.neurips.cc/paper_files/paper/2022/file/b1efde53be364a73914f58805a001731-Paper-Conference.pdf},
 volume = {35},
 year = {2022}
}

@inproceedings{sbert,
    title = "Sentence-{BERT}: Sentence Embeddings using {S}iamese {BERT}-Networks",
    author = "Reimers, Nils  and
      Gurevych, Iryna",
    editor = "Inui, Kentaro  and
      Jiang, Jing  and
      Ng, Vincent  and
      Wan, Xiaojun",
    booktitle = "Proceedings of the 2019 Conference on Empirical Methods in Natural Language Processing and the 9th International Joint Conference on Natural Language Processing (EMNLP-IJCNLP)",
    month = nov,
    year = "2019",
    address = "Hong Kong, China",
    publisher = "Association for Computational Linguistics",
    url = "https://aclanthology.org/D19-1410",
    doi = "10.18653/v1/D19-1410",
    pages = "3982--3992"
}

@inproceedings{ni-etal-2022-large,
    title = "Large Dual Encoders Are Generalizable Retrievers",
    author = "Ni, Jianmo  and
      Qu, Chen  and
      Lu, Jing  and
      Dai, Zhuyun  and
      Hernandez Abrego, Gustavo  and
      Ma, Ji  and
      Zhao, Vincent  and
      Luan, Yi  and
      Hall, Keith  and
      Chang, Ming-Wei  and
      Yang, Yinfei",
    booktitle = "Proceedings of the 2022 Conference on Empirical Methods in Natural Language Processing",
    month = dec,
    year = "2022",
    address = "Abu Dhabi, United Arab Emirates",
    publisher = "Association for Computational Linguistics",
    url = "https://aclanthology.org/2022.emnlp-main.669",
    doi = "10.18653/v1/2022.emnlp-main.669",
    pages = "9844--9855",
}

@inproceedings{li-etal-2022-encoder,
    title = "An Encoder Attribution Analysis for Dense Passage Retriever in Open-Domain Question Answering",
    author = "Li, Minghan  and
      Ma, Xueguang  and
      Lin, Jimmy",
    booktitle = "Proceedings of the 2nd Workshop on Trustworthy Natural Language Processing (TrustNLP 2022)",
    month = jul,
    year = "2022",
    address = "Seattle, U.S.A.",
    publisher = "Association for Computational Linguistics",
    url = "https://aclanthology.org/2022.trustnlp-1.1",
    doi = "10.18653/v1/2022.trustnlp-1.1",
    pages = "1--11",
}

@inproceedings{schick-schutze-2021-exploiting,
    title = "Exploiting Cloze-Questions for Few-Shot Text Classification and Natural Language Inference",
    author = {Schick, Timo  and
      Sch{\"u}tze, Hinrich},
    booktitle = "Proceedings of the 16th Conference of the European Chapter of the Association for Computational Linguistics: Main Volume",
    month = apr,
    year = "2021",
    address = "Online",
    publisher = "Association for Computational Linguistics",
    url = "https://aclanthology.org/2021.eacl-main.20",
    doi = "10.18653/v1/2021.eacl-main.20",
    pages = "255--269",
}

@inproceedings{liu-etal-2022-makes,
    title = "What Makes Good In-Context Examples for {GPT}-3?",
    author = "Liu, Jiachang  and
      Shen, Dinghan  and
      Zhang, Yizhe  and
      Dolan, Bill  and
      Carin, Lawrence  and
      Chen, Weizhu",
    booktitle = "Proceedings of Deep Learning Inside Out (DeeLIO 2022): The 3rd Workshop on Knowledge Extraction and Integration for Deep Learning Architectures",
    month = may,
    year = "2022",
    address = "Dublin, Ireland and Online",
    publisher = "Association for Computational Linguistics",
    url = "https://aclanthology.org/2022.deelio-1.10",
    doi = "10.18653/v1/2022.deelio-1.10",
    pages = "100--114",
}

@inproceedings{liang-etal-2020-towards,
    title = "Towards Debiasing Sentence Representations",
    author = "Liang, Paul Pu  and
      Li, Irene Mengze  and
      Zheng, Emily  and
      Lim, Yao Chong  and
      Salakhutdinov, Ruslan  and
      Morency, Louis-Philippe",
    booktitle = "Proceedings of the 58th Annual Meeting of the Association for Computational Linguistics",
    month = jul,
    year = "2020",
    publisher = "ACL",
    pages = "5502--5515",
}

@article{Caton2020FairnessIM,
  title={Fairness in Machine Learning: A Survey},
  author={Simon Caton and Christian Haas},
  journal={ArXiv},
  year={2020},
  volume={abs/2010.04053}
}

@inproceedings{inprocessing,
author = {Celis, L. Elisa and Huang, Lingxiao and Keswani, Vijay and Vishnoi, Nisheeth K.},
title = {Classification with Fairness Constraints: A Meta-Algorithm with Provable Guarantees},
year = {2019},
isbn = {9781450361255},
publisher = {Association for Computing Machinery},
address = {New York, NY, USA},
url = {https://doi.org/10.1145/3287560.3287586},
doi = {10.1145/3287560.3287586},
booktitle = {Proceedings of the Conference on Fairness, Accountability, and Transparency},
pages = {319–328},
numpages = {10},
location = {Atlanta, GA, USA},
series = {FAT* '19}
}

@inproceedings{post-processing,
author = {Chiappa, Silvia},
title = {Path-Specific Counterfactual Fairness},
year = {2019},
isbn = {978-1-57735-809-1},
publisher = {AAAI Press},
url = {https://doi.org/10.1609/aaai.v33i01.33017801},
doi = {10.1609/aaai.v33i01.33017801},
booktitle = {Proceedings of the Thirty-Third AAAI Conference on Artificial Intelligence and Thirty-First Innovative Applications of Artificial Intelligence Conference and Ninth AAAI Symposium on Educational Advances in Artificial Intelligence},
articleno = {957},
numpages = {8},
location = {Honolulu, Hawaii, USA},
series = {AAAI'19/IAAI'19/EAAI'19}
}

@inproceedings{blind-eye,
author = {Alvi, Mohsan and Zisserman, Andrew and Nell\r{a}ker, Christoffer},
title = {Turning a Blind Eye: Explicit Removal of Biases and Variation from Deep Neural Network Embeddings},
year = {2019},
booktitle = {ECCV 2018 Workshops},
pages = {556–572}
}

@inproceedings{DBLP:conf/sigir/RekabsazKS21,
  author    = {Navid Rekabsaz and
               Simone Kopeinik and
               Markus Schedl},
  title     = {Societal Biases in Retrieved Contents: Measurement Framework and Adversarial
               Mitigation of {BERT} Rankers},
  booktitle = {{SIGIR}},
  pages     = {306--316},
  publisher = {{ACM}},
  year      = {2021}
}

@inproceedings{Sen2020TowardsSR,
  title={Towards Socially Responsible AI: Cognitive Bias-Aware Multi-Objective Learning},
  author={Procheta Sen and Debasis Ganguly},
  booktitle={AAAI Conference on Artificial Intelligence},
  year={2020}
}

@inproceedings{gonen-goldberg-2019,
    title = "Lipstick on a Pig: {D}ebiasing Methods Cover up Systematic Gender Biases in Word Embeddings But do not Remove Them",
    author = "Gonen, Hila  and
      Goldberg, Yoav",
    booktitle = "Proc. of NAACL 2019",
    year = "2019",
    pages = "609--614",
}

@inproceedings{few_shot_fair,
author = {Mondal, Ishani and Sen, Procheta and Ganguly, Debasis},
title = {Multi-Objective Few-Shot Learning for Fair Classification},
year = {2021},
isbn = {9781450384469},
publisher = {Association for Computing Machinery},
address = {New York, NY, USA},
url = {https://doi.org/10.1145/3459637.3482146},
doi = {10.1145/3459637.3482146},
booktitle = {Proceedings of the 30th ACM International Conference on Information \& Knowledge Management},
pages = {3338–3342},
numpages = {5},
location = {Virtual Event, Queensland, Australia},
series = {CIKM '21}
}

@article{Abid2021LargeLM,
  title={Large language models associate Muslims with violence},
  author={Abubakar Abid and Maheen Farooqi and James Zou},
  journal={Nature Machine Intelligence},
  year={2021},
  volume={3},
  pages={461 - 463}
}

@inproceedings{llmcontentmoderation,
author = {Kolla, Mahi and Salunkhe, Siddharth and Chandrasekharan, Eshwar and Saha, Koustuv},
title = {LLM-Mod: Can Large Language Models Assist Content Moderation?},
year = {2024},
isbn = {9798400703317},
publisher = {Association for Computing Machinery},
address = {New York, NY, USA},
url = {https://doi.org/10.1145/3613905.3650828},
doi = {10.1145/3613905.3650828},
booktitle = {Extended Abstracts of the CHI Conference on Human Factors in Computing Systems},
articleno = {217},
numpages = {8},
location = {Honolulu, HI, USA},
series = {CHI EA '24}
}

@inproceedings{llmfinance,
author = {Li, Yinheng and Wang, Shaofei and Ding, Han and Chen, Hang},
title = {Large Language Models in Finance: A Survey},
year = {2023},
isbn = {9798400702402},
publisher = {Association for Computing Machinery},
address = {New York, NY, USA},
url = {https://doi.org/10.1145/3604237.3626869},
doi = {10.1145/3604237.3626869},
booktitle = {Proceedings of the Fourth ACM International Conference on AI in Finance},
pages = {374–382},
numpages = {9},
location = {Brooklyn, NY, USA},
series = {ICAIF '23}
}

@misc{llmlegal,
      title={A Short Survey of Viewing Large Language Models in Legal Aspect}, 
      author={Zhongxiang Sun},
      year={2023},
      eprint={2303.09136},
      archivePrefix={arXiv},
      primaryClass={cs.CL},
      url={https://arxiv.org/abs/2303.09136}, 
}

@misc{evaluatingmitigatingdiscrimination,
      title={Evaluating and Mitigating Discrimination in Language Model Decisions}, 
      author={Alex Tamkin and Amanda Askell and Liane Lovitt and Esin Durmus and Nicholas Joseph and Shauna Kravec and Karina Nguyen and Jared Kaplan and Deep Ganguli},
      year={2023},
      eprint={2312.03689},
      archivePrefix={arXiv},
      primaryClass={cs.CL},
      url={https://arxiv.org/abs/2312.03689}, 
}

@inproceedings{stochasticparrots,
author = {Bender, Emily M. and Gebru, Timnit and McMillan-Major, Angelina and Shmitchell, Shmargaret},
title = {On the Dangers of Stochastic Parrots: Can Language Models Be Too Big?},
year = {2021},
isbn = {9781450383097},
publisher = {Association for Computing Machinery},
address = {New York, NY, USA},
url = {https://doi.org/10.1145/3442188.3445922},
doi = {10.1145/3442188.3445922},
booktitle = {Proceedings of the 2021 ACM Conference on Fairness, Accountability, and Transparency},
pages = {610–623},
numpages = {14},
location = {Virtual Event, Canada},
series = {FAccT '21}
}

@inproceedings{subsetselectionfairness,
author = {Chandra, Manish and Ganguly, Debasis and Saha, Tulika and Ounis, Iadh},
title = { 'Choose your Data Wisely': Active Learning based Selection with Multi-Objective Optimisation for Mitigating Stereotypes},
year = {2023},
isbn = {9798400701245},
publisher = {Association for Computing Machinery},
address = {New York, NY, USA},
url = {https://doi.org/10.1145/3583780.3615261},
doi = {10.1145/3583780.3615261},
booktitle = {Proceedings of the 32nd ACM International Conference on Information and Knowledge Management},
pages = {3768–3772},
numpages = {5},
location = {Birmingham, United Kingdom},
series = {CIKM '23}
}

@inproceedings{icl_sensitivity_accuracy,
    title = "On the Relation between Sensitivity and Accuracy in In-Context Learning",
    author = "Chen, Yanda  and
      Zhao, Chen  and
      Yu, Zhou  and
      McKeown, Kathleen  and
      He, He",
    editor = "Bouamor, Houda  and
      Pino, Juan  and
      Bali, Kalika",
    booktitle = "Findings of the Association for Computational Linguistics: EMNLP 2023",
    month = dec,
    year = "2023",
    address = "Singapore",
    publisher = "Association for Computational Linguistics",
    url = "https://aclanthology.org/2023.findings-emnlp.12/",
    doi = "10.18653/v1/2023.findings-emnlp.12",
    pages = "155--167"
}

@inproceedings{xricl,
    title = "{XRICL}: Cross-lingual Retrieval-Augmented In-Context Learning for Cross-lingual Text-to-{SQL} Semantic Parsing",
    author = "Shi, Peng  and
      Zhang, Rui  and
      Bai, He  and
      Lin, Jimmy",
    editor = "Goldberg, Yoav  and
      Kozareva, Zornitsa  and
      Zhang, Yue",
    booktitle = "Findings of the Association for Computational Linguistics: EMNLP 2022",
    month = dec,
    year = "2022",
    address = "Abu Dhabi, United Arab Emirates",
    publisher = "Association for Computational Linguistics",
    url = "https://aclanthology.org/2022.findings-emnlp.384/",
    doi = "10.18653/v1/2022.findings-emnlp.384",
    pages = "5248--5259"
}

@inproceedings{antimuslimbias_llm,
author = {Abid, Abubakar and Farooqi, Maheen and Zou, James},
title = {Persistent Anti-Muslim Bias in Large Language Models},
year = {2021},
isbn = {9781450384735},
publisher = {Association for Computing Machinery},
address = {New York, NY, USA},
url = {https://doi.org/10.1145/3461702.3462624},
doi = {10.1145/3461702.3462624},
booktitle = {Proceedings of the 2021 AAAI/ACM Conference on AI, Ethics, and Society},
pages = {298–306},
numpages = {9},
location = {Virtual Event, USA},
series = {AIES '21}
}

@inproceedings{decodingTrust,
author = {Wang, Boxin and Chen, Weixin and Pei, Hengzhi and Xie, Chulin and Kang, Mintong and Zhang, Chenhui and Xu, Chejian and Xiong, Zidi and Dutta, Ritik and Schaeffer, Rylan and Truong, Sang T. and Arora, Simran and Mazeika, Manias and Hendrycks, Dan and Lin, Zinan and Cheng, Yu and Koyejo, Sanmi and Song, Dawn and Li, Bo},
title = {DecodingTrust: a comprehensive assessment of trustworthiness in GPT models},
year = {2023},
publisher = {Curran Associates Inc.},
address = {Red Hook, NY, USA},
booktitle = {Proceedings of the 37th International Conference on Neural Information Processing Systems},
articleno = {1361},
numpages = {108},
location = {New Orleans, LA, USA},
series = {NIPS '23}
}

@misc{ganguli2023capacitymoralselfcorrectionlarge,
      title={The Capacity for Moral Self-Correction in Large Language Models}, 
      author={Deep Ganguli and Amanda Askell and Nicholas Schiefer and Thomas I. Liao and Kamilė Lukošiūtė and Anna Chen and Anna Goldie and Azalia Mirhoseini and Catherine Olsson and Danny Hernandez and Dawn Drain and Dustin Li and Eli Tran-Johnson and Ethan Perez and Jackson Kernion and Jamie Kerr and Jared Mueller and Joshua Landau and Kamal Ndousse and Karina Nguyen and Liane Lovitt and Michael Sellitto and Nelson Elhage and Noemi Mercado and Nova DasSarma and Oliver Rausch and Robert Lasenby and Robin Larson and Sam Ringer and Sandipan Kundu and Saurav Kadavath and Scott Johnston and Shauna Kravec and Sheer El Showk and Tamera Lanham and Timothy Telleen-Lawton and Tom Henighan and Tristan Hume and Yuntao Bai and Zac Hatfield-Dodds and Ben Mann and Dario Amodei and Nicholas Joseph and Sam McCandlish and Tom Brown and Christopher Olah and Jack Clark and Samuel R. Bowman and Jared Kaplan},
      year={2023},
      eprint={2302.07459},
      archivePrefix={arXiv},
      primaryClass={cs.CL},
      url={https://arxiv.org/abs/2302.07459}, 
}

@misc{fairnesschatgpt,
      title={Fairness of ChatGPT}, 
      author={Yunqi Li and Lanjing Zhang and Yongfeng Zhang},
      year={2024},
      eprint={2305.18569},
      archivePrefix={arXiv},
      primaryClass={cs.LG},
      url={https://arxiv.org/abs/2305.18569}, 
}

@inproceedings{label_flipping,
    title = "Confronting {LLM}s with Traditional {ML}: Rethinking the Fairness of Large Language Models in Tabular Classifications",
    author = "Liu, Yanchen  and
      Gautam, Srishti  and
      Ma, Jiaqi  and
      Lakkaraju, Himabindu",
    editor = "Duh, Kevin  and
      Gomez, Helena  and
      Bethard, Steven",
    booktitle = "Proceedings of the 2024 Conference of the North American Chapter of the Association for Computational Linguistics: Human Language Technologies (Volume 1: Long Papers)",
    month = jun,
    year = "2024",
    address = "Mexico City, Mexico",
    publisher = "Association for Computational Linguistics",
    url = "https://aclanthology.org/2024.naacl-long.198/",
    doi = "10.18653/v1/2024.naacl-long.198",
    pages = "3603--3620"
}

@misc{constitutionalai,
      title={Constitutional AI: Harmlessness from AI Feedback}, 
      author={Yuntao Bai and Saurav Kadavath and Sandipan Kundu and Amanda Askell and Jackson Kernion and Andy Jones and Anna Chen and Anna Goldie and Azalia Mirhoseini and Cameron McKinnon and Carol Chen and Catherine Olsson and Christopher Olah and Danny Hernandez and Dawn Drain and Deep Ganguli and Dustin Li and Eli Tran-Johnson and Ethan Perez and Jamie Kerr and Jared Mueller and Jeffrey Ladish and Joshua Landau and Kamal Ndousse and Kamile Lukosuite and Liane Lovitt and Michael Sellitto and Nelson Elhage and Nicholas Schiefer and Noemi Mercado and Nova DasSarma and Robert Lasenby and Robin Larson and Sam Ringer and Scott Johnston and Shauna Kravec and Sheer El Showk and Stanislav Fort and Tamera Lanham and Timothy Telleen-Lawton and Tom Conerly and Tom Henighan and Tristan Hume and Samuel R. Bowman and Zac Hatfield-Dodds and Ben Mann and Dario Amodei and Nicholas Joseph and Sam McCandlish and Tom Brown and Jared Kaplan},
      year={2022},
      eprint={2212.08073},
      archivePrefix={arXiv},
      primaryClass={cs.CL},
      url={https://arxiv.org/abs/2212.08073}, 
}

@misc{fairnessnotion_aware_classification,
      title={Few-Shot Fairness: Unveiling LLM's Potential for Fairness-Aware Classification}, 
      author={Garima Chhikara and Anurag Sharma and Kripabandhu Ghosh and Abhijnan Chakraborty},
      year={2024},
      eprint={2402.18502},
      archivePrefix={arXiv},
      primaryClass={cs.CL},
      url={https://arxiv.org/abs/2402.18502}, 
}

@misc{iclfair_latent,
      title={Fair In-Context Learning via Latent Concept Variables}, 
      author={Karuna Bhaila and Minh-Hao Van and Kennedy Edemacu and Chen Zhao and Feng Chen and Xintao Wu},
      year={2024},
      eprint={2411.02671},
      archivePrefix={arXiv},
      primaryClass={cs.LG},
      url={https://arxiv.org/abs/2411.02671}, 
}

@inproceedings{implicit_gender_bias,
    title = "Uncovering Implicit Gender Bias in Narratives through Commonsense Inference",
    author = "Huang, Tenghao  and
      Brahman, Faeze  and
      Shwartz, Vered  and
      Chaturvedi, Snigdha",
    editor = "Moens, Marie-Francine  and
      Huang, Xuanjing  and
      Specia, Lucia  and
      Yih, Scott Wen-tau",
    booktitle = "Findings of the Association for Computational Linguistics: EMNLP 2021",
    month = nov,
    year = "2021",
    address = "Punta Cana, Dominican Republic",
    publisher = "Association for Computational Linguistics",
    url = "https://aclanthology.org/2021.findings-emnlp.326/",
    doi = "10.18653/v1/2021.findings-emnlp.326",
    pages = "3866--3873"
}

@inproceedings{civilcomments,
author = {Borkan, Daniel and Dixon, Lucas and Sorensen, Jeffrey and Thain, Nithum and Vasserman, Lucy},
title = {Nuanced Metrics for Measuring Unintended Bias with Real Data for Text Classification},
year = {2019},
isbn = {9781450366755},
publisher = {Association for Computing Machinery},
address = {New York, NY, USA},
url = {https://doi.org/10.1145/3308560.3317593},
doi = {10.1145/3308560.3317593},
booktitle = {Companion Proceedings of The 2019 World Wide Web Conference},
pages = {491–500},
numpages = {10},
location = {San Francisco, USA},
series = {WWW '19}
}

@inproceedings{icl_applied_ir,
author = {Parry, Andrew and Ganguly, Debasis and Chandra, Manish},
title = {"In-Context Learning" or: How I learned to stop worrying and love "Applied Information Retrieval"},
year = {2024},
isbn = {9798400704314},
publisher = {Association for Computing Machinery},
address = {New York, NY, USA},
url = {https://doi.org/10.1145/3626772.3657842},
doi = {10.1145/3626772.3657842},
booktitle = {Proceedings of the 47th International ACM SIGIR Conference on Research and Development in Information Retrieval},
pages = {14–25},
numpages = {12},
location = {Washington DC, USA},
series = {SIGIR '24}
}

@inproceedings{hatexplain,
  title={HateXplain: A Benchmark Dataset for Explainable Hate Speech Detection},
  author={Mathew, Binny and Saha, Punyajoy and Yimam, Seid Muhie and Biemann, Chris and Goyal, Pawan and Mukherjee, Animesh},
  booktitle={Proceedings of the AAAI Conference on Artificial Intelligence},
  volume={35},
  number={17},
  pages={14867--14875},
  year={2021}
}

@inproceedings{biasbios,
author = {De-Arteaga, Maria and Romanov, Alexey and Wallach, Hanna and Chayes, Jennifer and Borgs, Christian and Chouldechova, Alexandra and Geyik, Sahin and Kenthapadi, Krishnaram and Kalai, Adam Tauman},
title = {Bias in Bios: A Case Study of Semantic Representation Bias in a High-Stakes Setting},
year = {2019},
isbn = {9781450361255},
publisher = {Association for Computing Machinery},
address = {New York, NY, USA},
url = {https://doi.org/10.1145/3287560.3287572},
doi = {10.1145/3287560.3287572},
booktitle = {Proceedings of the Conference on Fairness, Accountability, and Transparency},
pages = {120–128},
numpages = {9},
location = {Atlanta, GA, USA},
series = {FAT* '19}
}

@inproceedings{icl_text_fair,
    title = "Selecting Shots for Demographic Fairness in Few-Shot Learning with Large Language Models",
    author = "Aguirre, Carlos Alejandro  and
      Sasse, Kuleen  and
      Cachola, Isabel Alyssa  and
      Dredze, Mark",
    editor = "Dementieva, Daryna  and
      Ignat, Oana  and
      Jin, Zhijing  and
      Mihalcea, Rada  and
      Piatti, Giorgio  and
      Tetreault, Joel  and
      Wilson, Steven  and
      Zhao, Jieyu",
    booktitle = "Proceedings of the Third Workshop on NLP for Positive Impact",
    month = nov,
    year = "2024",
    address = "Miami, Florida, USA",
    publisher = "Association for Computational Linguistics",
    url = "https://aclanthology.org/2024.nlp4pi-1.4/",
    doi = "10.18653/v1/2024.nlp4pi-1.4",
    pages = "50--67"
}

@techreport{llama32,
  title        = {Llama 3.2: Revolutionizing edge AI and vision with open, customizable models},
  author       = {{Meta AI}},
  institution  = {Meta Platforms, Inc.},
  year         = {2024},
  month        = sep,
  url          = {https://ai.meta.com/blog/llama-3-2-connect-2024-vision-edge-mobile-devices/},
  note = {Accessed: 2025-05-22}
}

@misc{singh2021independentethicalassessmenttext,
      title={Independent Ethical Assessment of Text Classification Models: A Hate Speech Detection Case Study}, 
      author={Amitoj Singh and Jingshu Chen and Lihao Zhang and Amin Rasekh and Ilana Golbin and Anand Rao},
      year={2021},
      eprint={2108.07627},
      archivePrefix={arXiv},
      primaryClass={cs.CY},
      url={https://arxiv.org/abs/2108.07627}, 
}

@inproceedings{lin2011class,
  title={A class of submodular functions for document summarization},
  author={Lin, Hui and Bilmes, Jeff},
  booktitle={Proceedings of the 49th Annual Meeting of the Association for Computational Linguistics: Human Language Technologies},
  pages={510--520},
  year={2011}
}

@inproceedings{wei2015submodularity,
  title={Submodularity in data subset selection and active learning},
  author={Wei, Kai and Iyer, Rishabh and Bilmes, Jeff},
  booktitle={International Conference on Machine Learning},
  pages={1954--1962},
  year={2015},
  organization={PMLR}
}

@article{nemhauser1978analysis,
  title={An analysis of approximations for maximizing submodular set functions---I},
  author={Nemhauser, George L and Wolsey, Laurence A and Fisher, Marshall L},
  journal={Mathematical programming},
  volume={14},
  number={1},
  pages={265--294},
  year={1978},
  publisher={Springer}
}

@book{fujishige2005submodular,
  title={Submodular functions and optimization},
  author={Fujishige, Satoru},
  year={2005},
  publisher={Elsevier}
}

@article{wolsey1982,
  title={An analysis of the greedy algorithm for the submodular set cover problem},
  author={Wolsey, Laurence A},
  journal={Mathematical Programming},
  volume={24},
  number={1},
  pages={110--119},
  year={1982},
  publisher={Springer}
}

@inproceedings{mirzasoleiman2015lazier,
  title={Lazier than lazy greedy: Surpassing the $\mathcal{O}(nk)$ barrier},
  author={Mirzasoleiman, Baharan Bansal and Badanidiyuru, Ashwinkumar and Karbasi, Amin and Krause, Andreas},
  booktitle={International Conference on Machine Learning},
  pages={862--871},
  year={2015},
  organization={PMLR}
}

@article{cornuejols1977uncapacitated,
  title   = {On the Uncapacitated Location Problem},
  author  = {Cornu{\'e}jols, G{\'e}rard and Nemhauser, George L. and Wolsey, Laurence A.},
  journal = {Annals of Discrete Mathematics},
  volume  = {1},
  pages   = {163--177},
  year    = {1977},
  publisher = {Elsevier}
}

@book{mirchandani1990discrete,
  title     = {Discrete Location Theory},
  editor    = {Mirchandani, Pankaj B. and Francis, Richard L.},
  series    = {Wiley-Interscience Series in Discrete Mathematics and Optimization},
  year      = {1990},
  publisher = {John Wiley \& Sons},
  address   = {New York}
}

@inproceedings{deshpande2024end,
  title={An End-to-End Submodular Framework for Data-Efficient In-Context Learning},
  author={Deshpande, Amit and Kumari, Surabhi and Bilmes, Jeff and Sharma, Ashish},
  booktitle={Findings of the Association for Computational Linguistics: NAACL 2024},
  pages={3328--3345},
  year={2024}
  }

@inproceedings{ye2023compositional,
  author       = {Jiacheng Ye and
                  Zhiyong Wu and
                  Jiangtao Feng and
                  Tao Liu and
                  Weidi Luo and
                  Lingpeng Kong and
                  Lei Li},
  title        = {Compositional Exemplar Selection for In-Context Learning},
  booktitle    = {Proceedings of the 2023 Conference on Empirical Methods in Natural Language Processing (EMNLP)},
  pages        = {6994--7012},
  publisher    = {Association for Computational Linguistics},
  year         = {2023},
  url          = {https://aclanthology.org/2023.emnlp-main.433}
}

@inproceedings{halim-etal-2025-jury,
    title = "Let The Jury Decide: Fair Demonstration Selection for In-Context Learning through Incremental Greedy Evaluation",
    author = "Halim, Sadaf Md. and 
              Zhao, Chen and 
              Wu, Xintao and 
              Khan, Latifur and 
              Grant, Christan and 
              Rahman, Fariha Ishrat and 
              Chen, Feng",
    booktitle = "Findings of the Association for Computational Linguistics: ACL 2025",
    month = jul,
    year = "2025",
    publisher = "Association for Computational Linguistics",
    pages = "18914--18931",
    url = "https://aclanthology.org/2025.findings-acl.968",
    doi = "10.18653/v1/2025.findings-acl.968"
}

@article{chouldechova2017fair,
  author    = {Chouldechova, Alexandra},
  title     = {Fair prediction with disparate impact: A study of bias in recidivism prediction instruments},
  journal   = {Big data},
  volume    = {5},
  number    = {2},
  pages     = {153--163},
  year      = {2017},
  publisher = {Mary Ann Liebert, Inc. 140 Huguenot Street, 3rd Floor New Rochelle, NY 10801 USA}
}

@inproceedings{hardt2016equality,
  author    = {Hardt, Moritz and Price, Eric and Srebro, Nati},
  title     = {Equality of opportunity in supervised learning},
  booktitle = {Advances in Neural Information Processing Systems (NeurIPS)},
  volume    = {29},
  pages     = {3315--3323},
  year      = {2016}
}

@inproceedings{diana2021minimax,
  author    = {Diana, Emily and Gill, Wesley and Kearns, Michael and Kenthapadi, Krishnaram and Roth, Aaron},
  title     = {Minimax Group Fairness: Algorithms and Experiments},
  booktitle = {Proceedings of the AAAI/ACM Conference on AI, Ethics, and Society (AIES)},
  pages     = {153--163},
  year      = {2021}
}

@inproceedings{martinez20a,
  author    = {Martinez, Natalia and Bertran, Martin and Sapiro, Guillermo},
  title     = {Minimax Pareto Fairness: A Multi Objective Perspective},
  booktitle = {Proceedings of the International Conference on Machine Learning (ICML)},
  pages     = {6755--6764},
  year      = {2020}
}

@inproceedings{10.1145/3597503.3639083,
author = {Chen, Zhenpeng and Zhang, Jie M. and Sarro, Federica and Harman, Mark},
title = {Fairness Improvement with Multiple Protected Attributes: How Far Are We?},
year = {2024},
isbn = {9798400702174},
publisher = {Association for Computing Machinery},
address = {New York, NY, USA},
url = {https://doi.org/10.1145/3597503.3639083},
doi = {10.1145/3597503.3639083},
articleno = {160},
numpages = {13},
location = {Lisbon, Portugal},
series = {ICSE '24}
}

@misc{phi4mini2025,
      title={Phi-4-Mini Technical Report: Compact yet Powerful}, 
      author={Microsoft},
      year={2025},
      eprint={2503.01743},
      archivePrefix={arXiv},
      primaryClass={cs.CL}
}

@article{qwen2.5,
  title={Qwen2.5 Technical Report},
  author={{Qwen Team}},
  journal={arXiv preprint arXiv:2412.15115},
  year={2024},
  note={Submitted December 2024}
}

@article{bergstra2012random,
  title={Random search for hyper-parameter optimization},
  author={Bergstra, James and Bengio, Yoshua},
  journal={Journal of Machine Learning Research},
  volume={13},
  number={2},
  year={2012}
}

@article{bach2013submodular,
  author  = {Francis Bach},
  title   = {Learning with Submodular Functions: A Convex Optimization Perspective},
  journal = {Foundations and Trends in Machine Learning},
  volume  = {6},
  number  = {2--3},
  pages   = {145--373},
  year    = {2013}
}

@article{efron1979bootstrap,
title={Bootstrap Methods: Another Look at the Jackknife},
author={Efron, Bradley},
journal={The Annals of Statistics},
volume={7},
number={1},
pages={1--26},
year={1979}
}

\clearpage
\appendix

\section{Appendix} \label{sec:appendix}
% \input{tabledefs/notations}

% \subsection{Notations} \label{sec:appendix:subsec:notations}
% Table~\ref{tab:notations} presents a summary of the notations used in this paper.

\subsection{Datasets} \label{sec:appendix:subsec:datasets}
We conduct our text classification experiments on three standard datasets.

%\uls
\noindent \textbf{HateXplain}:
HateXplain\cite{hatexplain} is a hate speech classification dataset consisting of 
% around 20,000 
posts from Twitter and Gab. We perform the same data pre-processing as \cite{hatexplain}, i.e., use majority voting to decide final class label and attributes. If there is no majority
in class label, we discard the example. In this study, we conduct experiments using one sensitive attribute: \textit{Ethnicity} since it is the only attribute with more than 100 examples in the overall dataset for each of its values. We split the dataset in 60:20:20 ratio to obtain train, validation and test sets. Such a split ensures that there are at least 50 instances for each attribute values in the test set. The final train, validation and test set sizes are 11,537, 3,845 and 3,845 respectively. The average length of the posts is 23 words.

\noindent \textbf{BiasBios}:
BiasBios\cite{biasbios} is a collection of English documents from CommonCrawl that contains biographies and the task is to predict profession given the biography. We select professions (labels) that have more than 1000 examples of biographies for each gender in the test set, similar to \cite{icl_text_fair}. This yields the following 8 labels: \texttt{Attorney}, \texttt{Dentist}, \texttt{Journalist}, \texttt{Photographer}, \texttt{Physician}, \texttt{Professor}, \texttt{Psychologist} and \texttt{Teacher}. The final train, validation and test set sizes are 183,638, 70,628 and 28,260 respectively. The average length of the biographies is 61 words.

\noindent \textbf{Civil-Comments}:
The Civil-Comments dataset
% \footnote{\url{https://www.kaggle.com/c/jigsaw-unintended-bias-in-toxicity-classification}}
\cite{civilcomments}, published by Google and Jigsaw,
% over the course of the `Toxic Comment Classification Challenge’ on Kaggle
includes 1.8 million user comments from Wikipedia talk pages containing labels for toxicity, and is the largest publicly available dataset for the task. While all of the comments are labeled for toxicity, only a subset of 450,000 comments are labeled for identity. Only the attributes with more than 500 examples in the test set for each of its values are included in the fairness evaluation\footnote{\url{https://www.kaggle.com/c/jigsaw-unintended-bias-in-toxicity-classification}}. We conduct our experiments on the subset of the dataset having these attribute information available, for computational efficiency. All the baseline and proposed approaches are run on this same setting to ensure that the results are comparable. The final train, validation and test set sizes are 138,794, 15,448 and 15,564, respectively, with 77 words on an average for each document.

% \input{figdefs/lambda_sensitivity}

% \subsection{Equalised Odds Difference ($\Delta\text{EO}$)} \label{sec:appendix:subsec:eo}

% To evaluate group fairness in a general multi-class and multi-attribute setting, we formalise the Equalised Odds Difference using a worst-case minimax framework \cite{diana2021minimax, martinez20a}. Following \citet{diana2021minimax}, this approach quantifies system constraints by optimising for the absolute worst-performing demographic or class slice. By tracking the maximum unfairness in the system, we ensure that no single group is overlooked or hidden behind a good overall average. Formally, let $\pazocal{Y}$ denote the set of all possible target classes, and let $\pazocal{G}$ represent the set of all sensitive attributes (intersectional sub-groups in case of multiple attributes \cite{10.1145/3597503.3639083}) evaluated independently. For each true class $y \in \pazocal{Y}$ and predicted class $c \in \pazocal{Y}$, $\Delta\text{EO}$ calculates the maximum absolute disparity between the highest-performing and lowest-performing demographic groups:

% $$\begin{aligned}
% \Delta\text{EO} = \max_{c, y \in \pazocal{C}} & \Big( \max_{g \in \pazocal{G}} P(\hat{Y} = c \mid Y = y, G = g) \\
% & - \min_{g \in \pazocal{G}} P(\hat{Y} = c \mid Y = y, G = g) \Big).
% \end{aligned}$$

\end{document}